\documentclass[11pt,a4paper]{article}
\usepackage{times,latexsym}
\usepackage{url}
\usepackage[T1]{fontenc}
\usepackage{amsmath}
\usepackage{amsfonts}
\usepackage{booktabs}
\usepackage{tabularx}
\usepackage{float}
\usepackage{graphicx}
\usepackage{multirow}
\usepackage{pdflscape}
\usepackage{caption}
\usepackage{framed}
\usepackage{algorithm}
\usepackage{algorithmic}
\usepackage[acceptedWithA]{tacl2021v1}
\newcolumntype{L}[1]{>{\raggedright\arraybackslash}p{#1}} 
\newcolumntype{C}[1]{>{\centering\arraybackslash}p{#1}}   
\newcolumntype{R}[1]{>{\raggedleft\arraybackslash}p{#1}}  

\usepackage{xspace,mfirstuc,tabulary}

\newif\iftaclinstructions
\taclinstructionsfalse 
\iftaclinstructions
\renewcommand{\confidential}{}
\renewcommand{\anonsubtext}{(No author info supplied here, for consistency with
TACL-submission anonymization requirements)}
\newcommand{\instr}
\fi

\iftaclpubformat 

\else

\fi

\title{Enhanced Two-Phase Membership Inference Attacks on Large Language Models}

\author{
  Ahmad Mohammadi$^\diamond$ \quad Ivan Habernal$^\diamond$
  \\
  \ \\
  $^\diamond$Trustworthy Human Language Technologies
  \\
  Research Center for Trustworthy AI
  \\
  Faculty of Computer Science, Ruhr University Bochum
  \\
  Germany
  \\
  \texttt{ahmad.mohammadi@ruhr-uni-bochum.de}
  \\
  \texttt{ivan.habernal@ruhr-uni-bochum.de}
}

\usepackage{microtype}
\newcommand{\rhoApertusNM}{$\rho=-0.06$, $p=0.59$}
\newcommand{\nApertusNM}{80}
\newcommand{\spanApertusNM}{1942--2025}
\newcommand{\rhoPythiaNM}{$\rho=0.09$, $p=0.53$}
\newcommand{\nPythiaNM}{53}
\newcommand{\betaMemberLlama}{$\beta=0.35$, $p<10^{-5}$}
\newcommand{\betaYearLlama}{$\beta=-0.009$/decade, $p=0.07$}
\newcommand{\aurocDapertus}{0.44 [0.31, 0.58]}
\newcommand{\aurocDapertusWide}{0.53 [0.39, 0.65]}
\newcommand{\aurocDpythia}{0.38 [0.17, 0.61]}
\newcommand{\aurocDllamaSameEra}{0.58 [0.38, 0.78]}
\newcommand{\blindProxyAUROC}{1.000}
\newcommand{\blindValAUROC}{1.000}
\newcommand{\blindYoudenYear}{2018}
\newcommand{\blindTargetFlags}{15/22}

\date{}

\begin{document}

\maketitle

\begin{abstract}
Membership inference attacks (MIAs) on large language models (LLMs) compromise privacy by identifying whether a specific data sample was included in the model's training dataset, exploiting the empirical observation that LLMs remember the data they were trained on. The goal of MIA is to detect a signal during the inference phase that indicates whether the data were me\-mo\-ri\-zed. However, existing research doubts that MIA works reliably on LLMs, and if so, it requires a large number of documents. In this work, we address two open questions. First, by proposing \textbf{ETP-MIA} which significantly outperforms the existing state of the art, we demonstrate that the MIA works on LLMs even on short lengths of target text. Second, we test ETP-MIA in a challenging real-world scenario by auditing LLaMA3-70B for the use of copyrighted books. We identify several books whose memorization signals are consistent with membership in the pre-training data, and we show with additional control experiments that these signals cannot be explained by the age of the text or other properties unrelated to membership, offering a valuable method for real-world privacy auditing.\footnote{Our code is available at the following repo: \url{https://github.com/trusthlt/ETP-MIA}}
\end{abstract}

\begin{figure*}[!t]
  \centering
  \includegraphics[width=\textwidth]{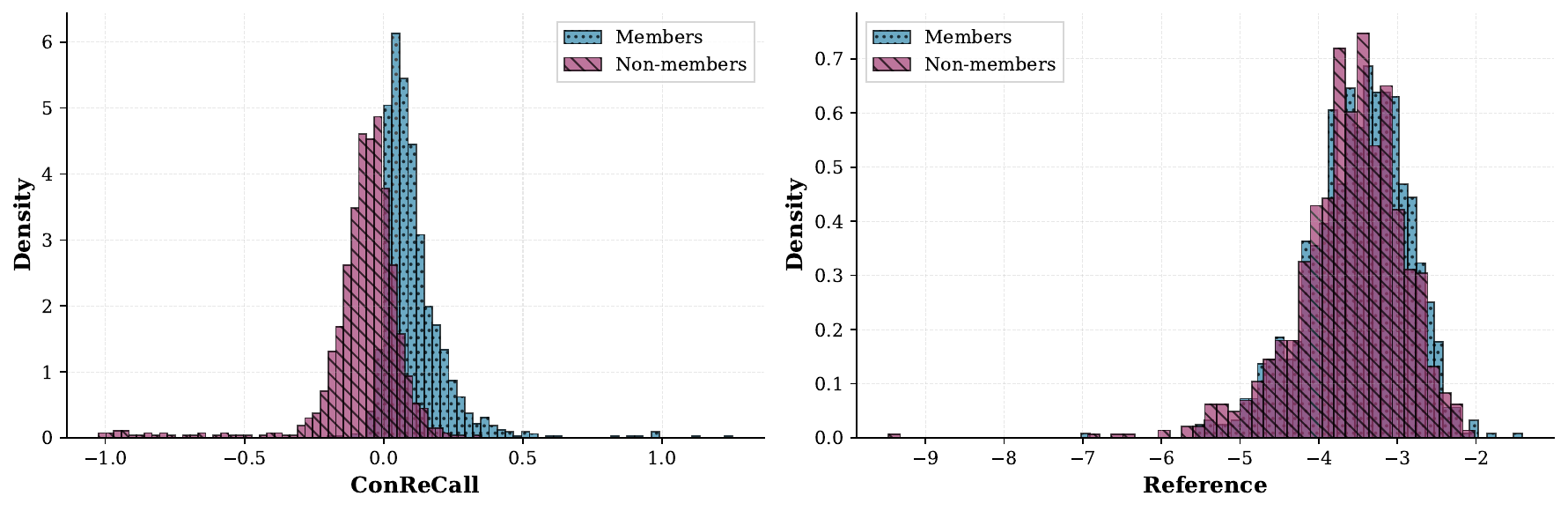}
  \small
  \caption{
    Distribution of member and non-member scores for two MIA features. Left: The ConReCall score~\citep{wang2024conrecall} clearly separates member and non-member tokens. This makes it very informative. Right: In contrast, the Reference likelihood score~\citep{Carlini2021Extracting} shows little difference between the two classes. This reveals that not all MIA signals are equally helpful. It motivates our feature selection approach, which focuses on scores that are useful and not redundant.
  }
  \label{fig:mia-score-distributions}
\end{figure*}

\section{Introduction}
\label{sec:intro}

The expansive use of web-scraped data to develop large language models presents serious privacy-related problems, as private, proprietary, or copyrighted data may be used to train a model without sufficient consent.\footnote{\textit{Kadrey v. Meta Platforms, Inc.}, No. 3:23-cv-03417 (N.D. Cal. 2023) (study authors claimed Meta trained the LLaMA, a Large Language Model, based on pirated books taken from shadow libraries without adequate consent).} The membership inference attack has been highlighted as a key method for revealing the unauthorized use of private data; it will answer whether a specific data sample was included in a model's training data~\citep{shokri2017membership}.

Even with advancements in MIA research, current approaches have an essential limitation: they are not robust across text lengths and domains. Many state-of-the-art approaches require large documents to produce reliable results~\citep{puerto-etal-2025-scaling} or do not generalize across different datasets and domain definitions~\citep{Duan2024Membership, wang2024conrecall}. These variations limit the usefulness of the results since text in the real world varies from short single sentences to long documents.

In this paper we ask these two research questions.
First, despite previous researches claiming that MIA is not applicable in LLMs~\citep{NEURIPS2024_e01519b4}, especially for paragraph level of target text~\citep{puerto-etal-2025-scaling}, does combining multiple MIA attack scores result in higher membership detection accuracy in large language models?
Second, can membership inference method reliably detect if specific content was used in a model's training data under real-world conditions where no information about the training set is publicly available?

We introduce \textbf{ETP-MIA}, a framework that combines multiple membership signals. Rather than treating all signals equally or simply combining them all, we use information theory-based feature selection to identify which signals have true discriminative power. Our main hypothesis is that some of the MIA signals differ significantly in informativeness. As shown in Figure~\ref{fig:mia-score-distributions}, while the signal obtained from the ConReCall method~\citep{wang2024conrecall} clearly separates member tokens from non-member tokens, others, such as Reference likelihood~\citep{Carlini2021Extracting} provide virtually no discriminative information. By consistently identifying, utilizing, and prioritizing useful signals, ETP-MIA leads to enhanced performance. It should be noted that performance gains come only with increased computation costs, involving computing all individual MIA scores.

We conduct two main sets of experiments. First, we benchmark our method on three datasets and compare it to previous works. We report the Area under the Receiver Operating Characteristic Curve (AUROC) as the main metric in this part, following prior works~\citep{Shi2023Detecting, zhang2025mink, xie2024recall, wang2024conrecall} (Section~\ref{sec:benchmark}).
Second, we use our method in an uncontrolled environment to present a real world use case of MIA on a target model (Section ~\ref{sec:usecase}).

\section{Related work}

In recent years, membership inference attacks have attracted attention, especially in terms of machine learning privacy. Initial methods included reference-based methods~\citep{carlini2022firstprinciples}, compression-based attacks like Zlib~\citep{Carlini2021Extracting}, and loss-based methods~\citep{Yeom2018Privacy}. All of these early methods contributed to the study of privacy in the neural model domain.

MIA methods can be partitioned by their access assumptions. \textit{Black-box attacks} require access to the outputs of the model only (generated text), making them very practical, but generally less accurate~\citep{shokri2017membership}. \textit{White-box attacks} allow access to model parameters and gradients which can achieve high accuracies~\citep{DBLP:conf/sp/NasrSH19}, but assume access to model internals, which is unrealistic for production LLMs.

Our work focuses on \textit{gray-box attacks}, or attacks that assume access to token-level logits or probabilities, which we see as a balance of practicality versus effectiveness. This is especially relevant since many LLM application programming interfaces offer this access. Several recent LLM-specific MIA works have been done within this gray-box paradigm~\citep{Shi2023Detecting, wang2024conrecall, puerto-etal-2025-scaling}.

\textsc{Min-K\%++}~\citep{zhang2025mink} and \textsc{ConReCall}~\citep{wang2024conrecall} provide better scoring methods to more clearly differentiate between member and non-member tokens. Although these methods yield promising results in some cases, their effectiveness varies between models and data sets. Individual signals often show high false positive rates or provide redundant information with shorter inputs such as sentences or paragraphs.

Existing MIA signals fall into three categories. \emph{Absolute confidence signals}, such as perplexity and loss~\citep{Yeom2018Privacy} and Min-K\%~\citep{Shi2023Detecting}, measure the model's raw output. \emph{Relative confidence signals} compare the raw output against a baseline: Reference Likelihood \citep{Carlini2021Extracting}, Min-K\%++ \citep{zhang2025mink}, and zlib \citep{Carlini2021Extracting}. \emph{Contextual signals}, such as ReCaLL \citep{xie2024recall}, ConReCall \citep{wang2024conrecall}, and our TokMI, test model behavior using surrounding context and tend to generalize better because they capture model-specific behavior rather than text-level properties. However, individual signals are unreliable on short text, vary across models, and can be affected by distribution shift between members and non-members \citep{meeus2025sok}. On temporally split evaluation sets, even blind baselines that never look at the model can outperform MIA scores \citep{DBLP:conf/sp/DasZT25}, and a calibration step fitted on such a split can absorb the shift rather than the membership signal. We test our real-world pipeline for this problem directly in \S\ref{sec:temporal}.

ScaleUp \citep{puerto-etal-2025-scaling} combines multiple MIA scores but treats all signals uniformly without checking which are informative. ETP-MIA instead uses feature selection to identify the most discriminative signals, ensemble aggregation to capture interactions between them, and statistical testing to make calibrated book-level decisions.


\begin{figure*}[!t]
  \centering
  \includegraphics[width=0.9\textwidth,trim={1cm 3cm 1.9cm 3.5cm},clip]{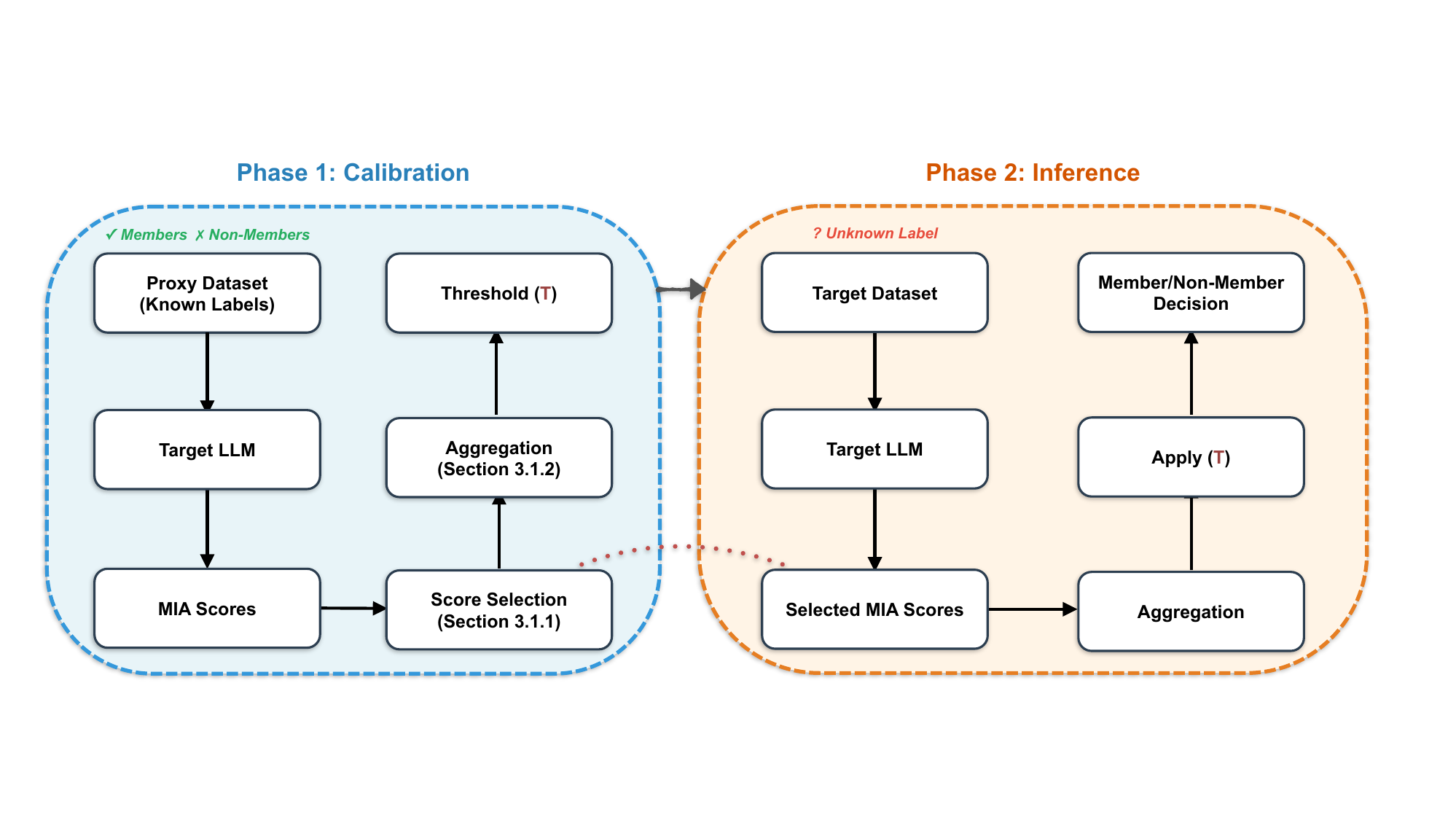}
    \caption{The ETP-MIA for membership inference attacks consists of two phases: calibration (on the left) and inference (on the right). In the calibration phase, we first employ proxy examples that come with the ground truth labels to: (1) compute MIA scores from the target LLM, (2) conduct a information-theoretic feature selection for finding discriminative scores, (3) create a classifier as an ensemble aggregator, and (4) select a decision threshold $T$ at the 95th percentile using the Anderson-Darling test. For the inference phase, we apply our previous aggregation method to the target examples without knowing the truth membership, using only the selected MIA features and the $T$ threshold to produce binary membership outputs.}

  \label{fig:pipeline}
\end{figure*}

\section{Method}
\label{sec:method}

Our approach addresses the limitations of existing MIA methods through a two-phase framework that systematically identifies and leverages the most discriminative membership signals. Figure~\ref{fig:pipeline} illustrates our pipeline, which consists of a calibration phase using proxy data with known membership labels, followed by an inference phase that applies the learned configuration to target data with unknown membership status.

\textbf{Phase 1 (Calibration):} Given a proxy dataset with known membership labels, we extract multiple MIA scores from the target LLM, apply information-theoretic feature selection methods to identify the most discriminative scores, train an ensemble aggregator on the selected scores, and calibrate a decision threshold $\tau$ using statistical hypothesis testing.

\textbf{Phase 2 (Inference):} For target examples with unknown membership status, we compute only the previously selected MIA scores, apply the same aggregation method, and use the calibrated threshold to produce binary membership predictions.

More precisely, each phase operates through three stages. \textbf{(1)~Score Extraction}: for each text chunk, we compute $d \approx 34$ MIA signals, producing a feature vector $\mathcal{F} = (s_1, \ldots, s_d)$. \textbf{(2)~Score Selection}: a selector (CMI, KNN, or mRMR) reduces the space to $k$ non-redundant signals. \textbf{(3)~Aggregation \& Decision}: an ensemble aggregator produces per-chunk membership scores; for book-level decisions, we compare chunk score distributions against a non-member reference using the Anderson--Darling test with a Youden-calibrated threshold (Algorithm \ref{alg:etpmia}; details in Appendix~\ref{app:implementation}).


\begin{algorithm}[ht]
\caption{ETP-MIA: Enhanced Two-Phase Membership Inference}
\begin{algorithmic}[1]
\REQUIRE Target model $\mathcal{M}$, proxy set $\mathcal{D}_{\text{proxy}} = \{(x_i, y_i)\}$, target text $T$, selected features $k$
\ENSURE Membership decision $\hat{y} \in \{0, 1\}$
\medskip
\item[] \textbf{Phase 1: Calibration on proxy data}
\FOR{each chunk $x_i \in \mathcal{D}_{\text{proxy}}$}
  \STATE $\mathbf{f}_i \leftarrow \text{ExtractScores}(\mathcal{M}, x_i)$ \hfill $\triangleright$ $\mathbf{f}_i \in \mathbb{R}^d$, $d = 34$
\ENDFOR
\STATE $S^* \leftarrow \text{SelectFeatures}(\mathbf{F}_{\text{proxy}}, \mathbf{y}_{\text{proxy}}, k)$ \hfill $\triangleright$ Top-$k$ via CMI
\STATE $\mathcal{A} \leftarrow \text{TrainAggregator}(\mathbf{F}_{\text{proxy}}[S^*], \mathbf{y}_{\text{proxy}})$ \hfill $\triangleright$ Stacking ensemble
\medskip
\item[] \textbf{Phase 2: Inference on target text $T$}
\STATE Chunk $T$ into $\{c_1, \ldots, c_m\}$
\FOR{each chunk $c_j$}
  \STATE $s_j \leftarrow \mathcal{A}(\text{ExtractScores}(\mathcal{M}, c_j)[S^*])$
\ENDFOR
\item[] \textit{(a) Chunk-level:}
\STATE $\hat{y}_{c_j} \leftarrow \mathbf{1}[s_j > \tau^*]$ \hfill $\triangleright$ Direct threshold
\item[] \textit{(b) Document-level:}
\STATE $R \leftarrow \{s_i : y_i = 0\}$ \hfill $\triangleright$ Non-member reference scores
\STATE $A^2 \leftarrow \text{AndersonDarling}(\{s_1, \ldots, s_m\}, R)$
\STATE $\hat{y} \leftarrow \mathbf{1}[A^2 > \tau^*]$ \hfill $\triangleright$ $\tau^*$ from Youden's $J$
\RETURN $\hat{y}$
\end{algorithmic}
\label{alg:etpmia}
\end{algorithm}

The threshold $\tau^*$ is calibrated on proxy books using Youden's $J$ statistic \citep{youden1950index}.


\subsection{Enhanced aggregated scoring for MIA}

We improve membership inference by first selecting the most informative MIA signals, then combining them into a single membership score.

We first compute a collection of various token-level scores for each target unit (i.e., fixed-length token span):  Zlib compression score~\citep{Carlini2021Extracting}, Perplexity~\citep{Yeom2018Privacy}, Reference Likelihood~\citep{Carlini2021Extracting}, Min-K\%~\citep{Shi2023Detecting}, Min-K\%++~\citep{zhang2025mink}, ReCaLL~\citep{xie2024recall} and ConReCall~\citep{wang2024conrecall}.  For each unit, the entire procedure produces a vector $\mathcal{F}$ of $k$ scores, which are represented as $\mathcal{F} = (s_1, \ldots, s_k)$, where $k$ is the number of MIA scores that were utilized. Further technical details are available in the Appendix~\ref{app:implementation}.

We additionally propose \textbf{TokMI} (Token-level Membership Inference), which compares per-token surprise distributions against member and non-member references. Given a chunk $x = (t_1, \ldots, t_L)$, we compute per-token surprise $s_i = -\log p_{\mathcal{M}}(t_i \mid t_{<i})$. We collect all token surprises from known member proxy texts into $\mathcal{S}_{\text{mem}}$ and from non-members into $\mathcal{S}_{\text{non}}$, and fit univariate density estimates $\hat{f}_{\text{mem}}$, $\hat{f}_{\text{non}}$ using either KDE (Gaussian kernel with Silverman bandwidth~\citep{Silverman1986Density}) or histogram binning ($B=50$ bins, Laplace smoothing; see Appendix~\ref{app:tokmi_density} for full formulas). The chunk-level TokMI score is
\begin{equation}
\label{eq:tokmi}
\text{TokMI}(x) \!=\! \underset{i=1}{\overset{L}{\text{agg}}}\!\Big(\!\log \hat{f}_{\text{mem}}(s_i) - \log \hat{f}_{\text{non}}(s_i)\!\Big)
\end{equation}
where $\text{agg} \in \{\text{sum}, \text{avg}, \text{max}\}$.
This yields six variants (3 aggregations $\times$ 2 density methods). Including TokMI improves pipeline AUROC by 0.4--0.6\% and TokMI ranks 3rd among individual signal families (Appendix~\ref{app:tokmi_eval}, Tables~\ref{tab:tokmi}--\ref{tab:tokmi_individual}).

\subsubsection{Score selection}

We study the impact of each selector by selecting the highest $k\%$ of the scores, where $k$ is a tunable hyperparameter. This selection is based on the total number of scores available per token. In our experiments, we set $k$ to select 15 out of a total of 34 scores, based on the results of our ablation study described in section \ref{sec:ablation}.

The feature selectors we consider are defined as follows. We evaluate the effectiveness of each method and will report the most reliable method in the following sections.

\paragraph{CMI (Conditional Mutual Information)}~\citep{CoverThomas2006}:
For a score feature $x \in \mathcal{F}$, a label $y$, and the other scores $\mathcal{F} \setminus \{x\}$ as context $z$, the conditional mutual information is defined as:
$$
I(X; Y \mid Z) = \sum p(x,y,z) \log \frac{p(x,y \mid z)}{p(x \mid z)p(y \mid z)}
$$
Here, $I(x; y \mid z)$ measures how much additional information the score $x$ provides about the membership label $y$ that is not already captured by the rest of the scores $z$.

\paragraph{KNN (k-NN Mutual Information)}~\citep{kraskov2004estimating}:
We rank scores by their mutual information $I(x; y)$ with the membership 
label, estimated using the k-nearest neighbors method:
\begin{align*}
I(x; y) \approx \psi(k) - \langle\psi(n_x + 1)\rangle \\ 
- \langle\psi(n_y + 1)\rangle + \psi(N)
\end{align*}
where $\psi$ is the digamma function, $N$ is the sample size, and for each 
sample, $n_x$ and $n_y$ count neighbors within distance $\epsilon$ in the 
score space and the label space, respectively, where $\epsilon$ is set by the 
$k$-th nearest neighbor in the joint $(x,y)$ space. This non-parametric estimator 
provides reliable MI estimates without requiring density estimation. The top-$k$ 
scores are selected.

\paragraph{mRMR (Minimum Redundancy Maximum Relevance)}~\citep{DBLP:conf/icml/PengLD05}:
Given a desired subset size $k$, mRMR selects a subset $\mathcal{S} \subseteq \mathcal{F}$ of $k$ scores that maximizes:
\[
\frac{1}{k} \sum_{x \in \mathcal{S}} I(x; y) - \frac{1}{k^2} \sum_{x_i, x_j \in \mathcal{S}} I(x_i; x_j)
\]
The first term supports scores that closely relate to the membership label. The second term reduces the impact of duplicate pairs of scores. The parameter $k$ determines how many scores are chosen.

The reason for selecting these three selectors is that each of them captures a different and complementary aspect of information feature associated with membership inference.

CMI gives a measure of how much additional information a score feature offers the membership label given all the other scores. This is important in the context of our settings, as many scores are correlated or redundant, the quantity associated with CMI accounts for these correlations or redundancy.

KNN-Ranking provides a direct, non-parametric measure of each feature's individual association with the membership label through the k-nearest neighbors estimator, capturing both linear and non-linear dependencies without requiring distributional assumptions.

Finally, mRMR aims to balance predictive relevancy with diversity; by balancing relevance of scoring features to membership label asserting against redundancy of subsequent scoring features with non-membership label. This is especially useful for score selection tasks in which many metrics may produce highly overlapping signals.

\begin{table*}[!t]
\centering
\scriptsize
\setlength{\tabcolsep}{1.1pt}
\resizebox{\textwidth}{!}{
\begin{tabular}{clcccccccccccccccc}
\toprule
\multirow{2}{*}{Len.} & \multirow{2}{*}{Method} & \multicolumn{2}{c}{Mamba-1.4B} & \multicolumn{2}{c}{Pythia-2.8B} & \multicolumn{2}{c}{Pythia-6.9B} & \multicolumn{2}{c}{Pythia-12B} & \multicolumn{2}{c}{NeoX-20B} & \multicolumn{2}{c}{LLaMA3-8B} & \multicolumn{2}{c}{LLaMA3-70B} & \multicolumn{2}{c}{Average} \\
\cmidrule(lr){3-4} \cmidrule(lr){5-6} \cmidrule(lr){7-8} \cmidrule(lr){9-10} \cmidrule(lr){11-12} \cmidrule(lr){13-14} \cmidrule(lr){15-16} \cmidrule(lr){17-18}
& & AUROC & TPR & AUROC & TPR & AUROC & TPR & AUROC & TPR & AUROC & TPR & AUROC & TPR & AUROC & TPR & AUROC & TPR \\
\midrule
\multirow[c]{12}{*}[+1.5em]{32}
& Perplexity~\citep{Yeom2018Privacy} & 57.1 & 13.6 & 54.4 & 12.9 & 55.3 & 13.2 & 55.7 & 13.3 & 56.9 & 13.6 & 51.5 & 12.1 & 53.3 & 12.5 & 54.9 & 13.0 \\
& Reference~\citep{Carlini2021Extracting} & 54.0 & 12.8 & 52.7 & 12.3 & 57.7 & 13.5 & 52.7 & 12.3 & 58.2 & 13.6 & 52.4 & 12.4 & 56.5 & 13.3 & 54.9 & 12.9 \\
& Zlib~\citep{Carlini2021Extracting} & 51.1 & 12.1 & 54.3 & 12.8 & 55.4 & 13.0 & 55.8 & 13.1 & 57.1 & 13.4 & 51.7 & 12.1 & 50.3 & 11.9 & 53.7 & 12.6 \\
& Min-K\%~\citep{Shi2023Detecting} & 57.2 & 14.7 & 54.4 & 13.9 & 55.3 & 14.1 & 57.0 & 14.6 & 57.1 & 14.6 & 51.5 & 13.2 & 53.2 & 13.7 & 55.1 & 14.1 \\
& Min-K\%++~\citep{zhang2025mink} & 57.1 & 15.2 & 56.6 & 15.6 & 59.3 & 16.3 & 60.4 & 16.5 & 62.0 & 17.0 & 55.8 & 15.3 & 57.3 & 15.7 & 58.4 & 16.0 \\
& ReCaLL~\citep{xie2024recall} & 67.3 & 36.1 & 72.5 & 39.6 & 70.3 & 38.4 & 71.9 & 39.2 & 71.6 & 39.1 & 68.1 & 37.2 & 71.6 & 39.2 & 70.5 & 38.4 \\
& ConReCall~\citep{wang2024conrecall} & 71.1 & 59.9 & 77.3 & 62.6 & 76.7 & 62.3 & 77.9 & 62.9 & 77.2 & 62.6 & 79.2 & 63.8 & 75.1 & 61.9 & 76.4 & 62.3 \\
& ScaleUp~\citep{puerto-etal-2025-scaling} & 50.0 & 15.8 & 64.7 & 33.8 & 66.8 & 37.2 & 66.9 & 37.3 & 72.4 & 45.8 & 58.7 & 26.1 & 60.8 & 29.2 & 62.9 & 32.2 \\
& ETP-MIA & \textbf{75.2} & \textbf{70.2} & \textbf{80.5} & \textbf{73.4} & \textbf{81.2} & \textbf{74.0} & \textbf{81.7} & \textbf{74.5} & \textbf{82.9} & \textbf{75.4} & \textbf{82.3} & \textbf{75.1} & \textbf{82.0} & \textbf{74.8} & \textbf{80.8} & \textbf{74.6} \\
\midrule
\multirow[c]{13}{*}[+2.5em]{64}
& Perplexity~\citep{Yeom2018Privacy} & 55.7 & 11.8 & 55.9 & 11.9 & 56.9 & 12.1 & 57.9 & 12.3 & 59.5 & 12.6 & 50.3 & 10.6 & 52.5 & 11.1 & 55.6 & 11.8 \\
& Reference~\citep{Carlini2021Extracting} & 57.2 & 12.1 & 52.8 & 11.1 & 59.2 & 12.5 & 52.8 & 11.1 & 63.3 & 13.3 & 51.2 & 10.8 & 56.1 & 11.9 & 56.4 & 11.8 \\
& Zlib~\citep{Carlini2021Extracting} & 56.4 & 12.0 & 56.7 & 12.0 & 57.6 & 12.2 & 58.7 & 12.4 & 60.3 & 12.7 & 50.6 & 10.6 & 52.1 & 11.0 & 56.0 & 11.8 \\
& Min-K\%~\citep{Shi2023Detecting} & 55.8 & 15.3 & 55.9 & 15.3 & 57.6 & 15.8 & 58.0 & 15.9 & 59.9 & 16.5 & 52.1 & 14.3 & 52.4 & 14.4 & 56.0 & 15.4 \\
& Min-K\%++~\citep{zhang2025mink} & 60.3 & 16.8 & 63.9 & 17.7 & 63.9 & 17.7 & 66.5 & 18.4 & 68.6 & 18.9 & 55.1 & 15.1 & 56.6 & 15.5 & 62.1 & 17.2 \\
& ReCaLL~\citep{xie2024recall} & 77.7 & 46.8 & 81.5 & 48.7 & 77.7 & 46.8 & 80.2 & 48.3 & 78.7 & 47.3 & 72.3 & 43.5 & 74.3 & 44.7 & 77.5 & 46.6 \\
& ConReCall~\citep{wang2024conrecall} & 83.2 & 74.2 & 85.9 & 76.5 & 84.8 & 75.7 & 86.2 & 76.9 & 85.2 & 76.1 & 84.7 & 75.7 & 76.2 & 68.1 & 83.8 & 74.7 \\
& ScaleUp~\citep{puerto-etal-2025-scaling} & 62.4 & 23.4 & 63.9 & 25.5 & 66.3 & 28.7 & 66.5 & 28.9 & 72.1 & 36.4 & 58.9 & 20.1 & 60.9 & 22.8 & 64.4 & 26.5 \\
& ETP-MIA & \textbf{86.0} & \textbf{83.2} & \textbf{87.9} & \textbf{85.2} & \textbf{87.6} & \textbf{84.9} & \textbf{88.0} & \textbf{85.3} & \textbf{88.3} & \textbf{85.6} & \textbf{86.7} & \textbf{83.9} & \textbf{86.2} & \textbf{83.4} & \textbf{87.2} & \textbf{84.5} \\
\midrule
\multirow[c]{13}{*}[+2.5em]{128}
& Perplexity~\citep{Yeom2018Privacy} & 56.8 & 13.1 & 57.1 & 13.2 & 59.1 & 13.7 & 60.2 & 14.0 & 62.7 & 14.5 & 50.2 & 11.6 & 53.3 & 12.3 & 57.1 & 13.2 \\
& Reference~\citep{Carlini2021Extracting} & 62.0 & 14.3 & 57.9 & 13.4 & 62.4 & 14.5 & 62.7 & 14.6 & 65.7 & 15.3 & 51.6 & 12.0 & 56.6 & 13.1 & 59.9 & 14.0 \\
& Zlib~\citep{Carlini2021Extracting} & 57.0 & 13.1 & 57.2 & 13.1 & 59.3 & 13.6 & 60.4 & 13.9 & 62.9 & 14.5 & 50.5 & 11.6 & 51.8 & 11.9 & 57.0 & 13.1 \\
& Min-K\%~\citep{Shi2023Detecting} & 57.3 & 16.4 & 57.3 & 16.4 & 60.3 & 17.3 & 61.5 & 17.6 & 64.8 & 18.5 & 52.7 & 15.0 & 53.3 & 15.2 & 58.2 & 16.6 \\
& Min-K\%++~\citep{zhang2025mink} & 61.6 & 17.6 & 62.2 & 17.8 & 66.3 & 19.0 & 69.0 & 19.8 & 71.1 & 20.3 & 56.6 & 16.2 & 55.7 & 15.9 & 63.2 & 18.1 \\
& ReCaLL~\citep{xie2024recall} & 81.2 & 46.6 & 84.6 & 48.6 & 81.0 & 46.5 & 83.7 & 48.1 & 82.4 & 47.4 & 77.1 & 44.3 & 77.0 & 44.3 & 81.0 & 46.5 \\
& ConReCall~\citep{wang2024conrecall} & 86.7 & 73.4 & 89.9 & 76.1 & 88.9 & 75.3 & 90.5 & 76.7 & 89.5 & 75.9 & 90.0 & 76.3 & 80.1 & 68.0 & 88.0 & 74.5 \\
& ScaleUp~\citep{puerto-etal-2025-scaling} & 64.1 & 21.2 & 65.8 & 22.4 & 68.0 & 24.0 & 68.4 & 24.3 & 73.6 & 28.4 & 58.7 & 18.3 & 60.3 & 19.5 & 65.6 & 22.6 \\
& ETP-MIA & \textbf{89.2} & \textbf{83.8} & \textbf{91.5} & \textbf{85.3} & \textbf{92.2} & \textbf{85.9} & \textbf{92.7} & \textbf{86.4} & \textbf{90.9} & \textbf{84.6} & \textbf{92.1} & \textbf{85.5} & \textbf{91.6} & \textbf{85.1} & \textbf{91.4} & \textbf{85.2} \\
\bottomrule
\end{tabular}
}
\caption{Comparison of performance at different sequence lengths of WikiMIA and models. For each membership inference attack method, we report both AUROC and TPR@5\%FPR (abbreviated to TPR). The bolded number represent the best result in each column. Our ETP-MIA method outperforms all compared MIA methods in every configuration.}
\label{tab:wikimiaresults}
\end{table*}

\begin{figure}[!t]
  \centering
  \includegraphics[width=\columnwidth]{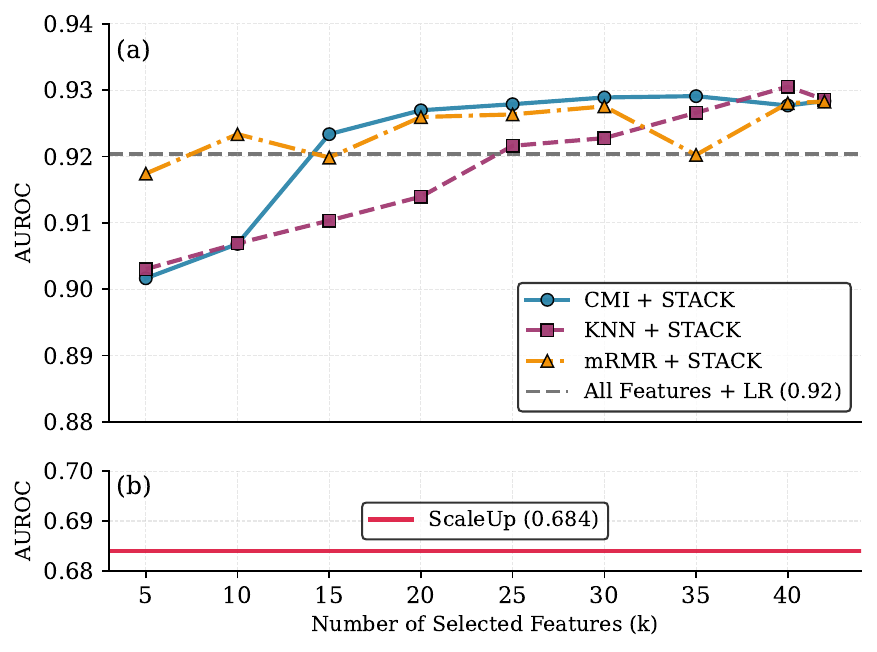}
  \caption{
AUROC performance as a function of selected scores ($k$) for three information-theoretic feature selection methods (CMI, KNN, mRMR) paired with its best performing aggregator (a). All methods surpass both the ScaleUp method (red solid line (b)) and approach or exceed the full scores set performance (gray dashed line). CMI achieves 0.930 AUROC with only 30 features (29\% reduction), KNN reaches 0.931 AUROC with 40 features, and mRMR demonstrates consistent performance across different values of $k$.}
  \label{fig:ablation}
\end{figure}
\subsubsection{Aggregation}

After the score selection, we have $k$ selected scores for each target unit that must be combined into a single membership score. We compare several aggregation strategies with different levels of expressiveness.

As our baseline, we use the \textbf{logistic regression (LR)} approach from~\citet{puerto-etal-2025-scaling}. To test whether more expressive models can better capture complex interactions between MIA signals, we expand this baseline with six additional approaches:

\textbf{Multi-Layer Perceptron (MLP)} is a two-layer feed-forward neural network, trained to predict membership probability from the selected score vector.

\textbf{STACK} is a stacked ensemble~\citep{wolpert1992stacked} that combines LR and MLP predictions through a meta-learner. First, we train LR and MLP base models using stratified k-fold cross-validation on the training set to obtain out-of-fold (OOF) predictions. These OOF predictions serve as meta-features that are used to train a logistic regression meta-learner.

\textbf{Maximum Mean Discrepancy (MMD)}~\citep{DBLP:journals/jmlr/GrettonBRSS12}: A kernel-based non-parametric method that estimates the distance between the distributions of score vectors for members and non-members.

\textbf{XGBoost}~\citep{chen2016xgboost}: A gradient-boosted tree ensemble that learns non-linear decision boundaries over the selected score vector.

\textbf{Random Forest}~\citep{breiman2001random}: A bagging-based tree ensemble that reduces variance through bootstrap aggregation of decision trees.

\textbf{Extended STACK (EXT\_STACK)}: An extension of STACK that broadens the base-learner pool to LR, MLP, XGB, and RF, with a logistic regression meta-learner via stacking~\citep{wolpert1992stacked}.

Among all aggregators, the tree-based and extended ensemble models (XGB, RF, EXT\_STACK) achieve mean AUROC 0.888--0.893 vs.\ 0.852 for the original STACK, with lower variance (Appendix~\ref{app:aggregator}, Tables~\ref{tab:newagg_ranking}--\ref{tab:newagg_cross}).

\begin{table}[!t]
\centering
\scriptsize
\setlength{\tabcolsep}{3.5pt}
\begin{tabular}{lccccccc}
\toprule
\textbf{Method} & \rotatebox{90}{\textbf{arXiv}} & \rotatebox{90}{\textbf{Wikipedia}} & \rotatebox{90}{\textbf{DM Math}} & \rotatebox{90}{\textbf{PubMed}} & \rotatebox{90}{\textbf{GitHub}} & \rotatebox{90}{\textbf{Pile CC}} & \rotatebox{90}{\textbf{HackerNews}} \\
\midrule
\multicolumn{8}{c}{\textit{Pythia-2.8B}} \\
\midrule
ScaleUp & 55.8 & 50.0 & 68.9 & 55.7 & 58.8 & 50.0 & 52.9 \\
ConReCall & 67.9 & 64.5 & 71.7 & 75.6 & 83.9 & 60.5 & 52.5 \\
Min-K\%++ & 74.6 & 63.6 & 73.0 & 68.6 & 84.0 & 59.3 & 61.5 \\
ReCaLL & 69.0 & 64.6 & 72.2 & 76.1 & 83.9 & 60.5 & 52.9 \\
Reference & 70.7 & 60.4 & 93.2 & 80.7 & 77.9 & 56.9 & 60.5 \\
Perplexity & 74.5 & 65.5 & 85.8 & 78.8 & 87.0 & 59.7 & 64.2 \\
Min-K\% & 68.3 & 65.7 & 91.0 & 79.4 & 87.0 & 60.0 & 64.2 \\
Zlib & 75.5 & 65.3 & 89.9 & 79.3 & 89.4 & 60.5 & \textbf{65.0} \\
ETP-MIA & \textbf{76.3} & \textbf{71.7} & \textbf{95.2} & \textbf{85.2} & \textbf{90.9} & \textbf{62.8} & 64.8 \\

\midrule
\multicolumn{8}{c}{\textit{Pythia-6.9B}} \\
\midrule
ScaleUp & 55.9 & 50.0 & 68.1 & 55.4 & 59.3 & 51.3 & 52.8 \\
ConReCall & 73.5 & 64.2 & 68.4 & 79.2 & 85.6 & 57.7 & 55.7 \\
Min-K\%++ & 69.2 & 67.2 & 71.0 & 68.3 & 86.0 & 59.8 & 61.3 \\
ReCaLL & 74.1 & 64.3 & 70.3 & 79.3 & 85.8 & 57.5 & 55.7 \\
Reference & 70.7 & 60.4 & 93.2 & 80.7 & 77.9 & 56.9 & 60.5 \\
Perplexity & 75.4 & 66.8 & 85.5 & 78.5 & 88.2 & 60.7 & 64.8 \\
Min-K\% & 75.4 & 67.0 & 90.0 & 79.2 & 88.2 & 61.4 & 64.9 \\
Zlib & 76.3 & 66.8 & 87.1 & 79.0 & 90.4 & 61.4 & 65.4 \\
ETP-MIA & \textbf{76.7} & \textbf{71.4} & \textbf{96.9} & \textbf{86.5} & \textbf{91.8} & \textbf{63.2} & \textbf{66.3} \\
\midrule
\multicolumn{8}{c}{\textit{Pythia-12B}} \\
\midrule
ScaleUp & 56.1 & 50.0 & 68.3 & 55.2 & 59.6 & 51.0 & 53.1 \\
ConReCall & 71.6 & 64.1 & 71.3 & 74.4 & 87.0 & 58.6 & 56.3 \\
Min-K\%++ & 70.9 & 68.6 & 71.0 & 69.6 & 87.5 & 61.9 & 61.9 \\
ReCaLL & 72.7 & 64.6 & 72.2 & 75.0 & 86.9 & 58.6 & 56.9 \\
Reference & 70.7 & 60.4 & 93.2 & 80.7 & 77.9 & 56.9 & 60.5 \\
Perplexity & 76.1 & 68.2 & 85.2 & 78.6 & 89.1 & 61.7 & 65.9 \\
Min-K\% & 76.2 & 68.7 & 91.0 & 79.5 & 89.1 & 62.2 & 65.9 \\
Zlib & 76.8 & 68.1 & 87.0 & 79.2 & 91.1 & 62.5 & 66.5 \\
ETP-MIA & \textbf{78.7} & \textbf{73.0} & \textbf{96.6} & \textbf{86.2} &\textbf{ 92.2 }& \textbf{64.1} & \textbf{66.7} \\

\midrule
\multicolumn{8}{c}{\textit{Mamba-1.4B}} \\
\midrule
ScaleUp & 50.0 & 50.0 & 50.0 & 50.0 & 50.0 & 50.0 & 50.0 \\
ConReCall & 77.4 & \textbf{62.3} & 78.7 & 80.7 & 80.4 & 53.8 & 53.7 \\
Min-K\%++ & 64.9 & 61.1 & 82.2 & 70.2 & 74.8 & 51.8 & 54.1 \\
ReCaLL & 77.5 & \textbf{62.3} & 80.3 & 80.9 & 80.5 & 53.1 & 54.0 \\
Reference & 65.0 & 60.0 & 73.0 & 72.0 & 70.0 & 56.0 & 57.0 \\
Perplexity & 78.9 & 60.9 & 93.7 & 78.8 & 86.7 & 54.8 & 52.5 \\
Min-K\% & 78.9 & 60.9 & 95.2 & 78.9 & 86.7 & 55.0 & 52.6 \\
Zlib & 59.2 & 50.1 & 70.4 & 51.8 & 59.1 & \textbf{58.0} & 53.3 \\
ETP-MIA & \textbf{81.9} & \textbf{62.3} & \textbf{95.9} & \textbf{82.0} & \textbf{92.4} & 57.6 & \textbf{55.7} \\

\midrule
\multicolumn{8}{c}{\textit{GPT-NeoX-20B}} \\
\midrule
ScaleUp & 50.0 & 50.0 & 50.0 & 50.0 & 50.0 & 50.0 & 50.0 \\
ConReCall & 81.4 & 68.4 & 85.8 & \textbf{84.7} & 86.8 & 56.1 & 56.0 \\
Min-K\%++ & 73.0 & 77.0 & 79.4 & 73.3 & 84.5 & 55.4 & 58.8 \\
ReCaLL & 81.9 & 68.1 & 85.8 & 84.6 & 86.8 & 55.5 & 56.3 \\
Reference & 66.0 & 64.0 & 85.0 & 80.0 & 83.0 & 55.0 & 58.0 \\
Perplexity & 81.5 & 68.6 & 94.0 & 80.1 & 87.8 & 57.9 & 56.4 \\
Min-K\% & 81.6 & 69.4 & 95.1 & 80.4 & 87.8 & 58.7 & 57.2 \\
Zlib & 59.2 & 50.1 & 70.4 & 51.7 & 59.0 & 57.9 & 53.4 \\
ETP-MIA & \textbf{84.1} & \textbf{78.7} & \textbf{97.2} & 84.2 & \textbf{93.6} & \textbf{59.3} & \textbf{59.9} \\

\bottomrule
\end{tabular}
\caption{MIMIR 7-gram results: AUROC scores are reported for various MIA methods. Bolded numbers indicate best result in each column. The ETP-MIA achieves the best performance across nearly all domains and model sizes.}
\label{tab:mimir7gram}
\end{table}

\subsection{Choosing the best score selection and aggregation methods}
Figure~\ref{fig:ablation} compares the performance of CMI, KNN, and mRMR across different numbers of selected scores on WikiMIA-128 with Pythia-6.9B, each paired with its best aggregator. All three methods exceed the ScaleUp baseline (0.684 AUROC) and approach or exceed using all 34 features with logistic regression (0.92 AUROC). Information-theoretic selection methods consistently match or exceed the performance of using all available scores while requiring significantly fewer scores—CMI with STACK achieves 0.930 AUROC with only 30 features (29\% reduction). This improvement is particularly pronounced for short text inputs, where careful feature selection successfully identifies reliable signals among noisy alternatives.

Based on these results and additional experiments in Section~\ref{sec:benchmark}, we recommend \emph{CMI + STACK} as the default configuration. CMI provides a rank ordering of discriminative MIA scores while reducing redundancy, and STACK ensemble aggregation models higher-order feature interactions, showing consistently strong performance across decision thresholds.

\begin{table*}[!t]
\centering
\footnotesize
\setlength{\tabcolsep}{4.5pt}
\begin{tabular}{l*{12}{r}}
\toprule
\multirow{2}{*}{{Method}} 
& \multicolumn{2}{c}{{Pythia-2.8B}} 
& \multicolumn{2}{c}{{Pythia-6.9B}} 
& \multicolumn{2}{c}{{Pythia-12B}} 
& \multicolumn{2}{c}{{NeoX-20B}} 
& \multicolumn{2}{c}{{Average}} \\
\cmidrule(lr){2-3} \cmidrule(lr){4-5} \cmidrule(lr){6-7} \cmidrule(lr){8-9} \cmidrule(lr){10-11}
& {AUROC} & {TPR} 
& {AUROC} & {TPR} 
& {AUROC} & {TPR} 
& {AUROC} & {TPR} 
& {AUROC} & {TPR} \\
\midrule
Perplexity~\citep{Yeom2018Privacy} & 50.7 & 14.6 & 59.6 & 26.8 & 63.9 & 21.9 & 65.2 & 21.1 & 59.9 & 21.1 \\
Reference~\citep{Carlini2021Extracting} & 48.8 & 13.2 & 56.8 & 24.0 & 61.0 & 19.5 & 63.0 & 19.2 & 57.4 & 19.0 \\
Zlib~\citep{Carlini2021Extracting} & 57.7 & 16.4 & 57.7 & 16.4 & 57.7 & 16.4 & 57.5 & 16.0 & 57.7 & 16.3 \\
Min-K\%~\citep{Shi2023Detecting} & 56.0 & 16.6 & 62.9 & 26.9 & 64.2 & 21.6 & 65.3 & 21.0 & 62.1 & 21.5 \\
Min-K\%++~\citep{zhang2025mink} & 59.5 & 28.3 & 59.0 & 28.0 & 64.7 & 35.4 & 76.3 & 56.8 & 64.9 & 37.1 \\
ReCaLL~\citep{xie2024recall} & 82.8 & 65.9 & 83.9 & 67.4 & 81.9 & 63.4 & 83.8 & 67.5 & 83.1 & 66.1 \\
ConReCall~\citep{wang2024conrecall} & 94.5 & 86.3 & 90.4 & 80.5 & 88.3 & 73.0 & 84.2 & 66.9 & 89.4 & 76.7 \\
ScaleUp~\citep{puerto-etal-2025-scaling} & 52.4 & 63.0 & 52.4 & 63.1 & 52.4 & 62.0 & 54.2 & 11.2 & 52.8 & 75.0\\
ETP-MIA & \textbf{96.4} & \textbf{91.1} & \textbf{95.4} & \textbf{90.2} & \textbf{94.5} & \textbf{86.4} & \textbf{93.4} & \textbf{83.5} & \textbf{94.9} & \textbf{87.8} \\
\bottomrule
\end{tabular}
\caption{Comparison of AUROC and TPR@5\%FPR across four models on the BookMIA dataset. Bolded number shows the best result in each column. }
\label{tab:bookmiaresults}
\end{table*}

\section{Benchmarking ETP-MIA}
\label{sec:benchmark}

In this part, we compare our method against a set of established methods. We reimplement the following MIA methods:  \textbf{PPL (Perplexity):} a metric for measuring the model confidence, where higher memorization levels are linked to lower numbers.  Here, we follow the definition in~\citet{Yeom2018Privacy}.  \textbf{Reference Likelihood:}  evaluates the degree to which the token's likelihood differs from that of a reference language model~\citep{Carlini2021Extracting}.  \textbf{Zlib Score for Compression:}  uses the input's Zlib entropy to estimate the degree of memorization~\citep{Carlini2021Extracting}.  \textbf{Min-K\% and Min-K\%++:} Token-level scoring methods that aggregate the lowest $k$ token log-likelihoods as MIA signals. The plus version compares the log-likelihood with expected probability of all tokens before the selection of minimum K scores~\citep{Shi2023Detecting, zhang2025mink}. \textbf{ReCaLL:} A new approach for performing the calculation based on the use of non-member data as a condition for the log-likelihood calculation~\citep{xie2024recall}. \textbf{ConReCall:} The extension of ReCaLL used both member and non-member data as a condition for the log-likelihood~\citep{wang2024conrecall}. \textbf{ScaleUp:} A recent ensemble-based method introduced by~\citet{puerto-etal-2025-scaling} that combines attack scores across different levels of granularity. All methods are evaluated under the same conditions.

\subsection{Benchmark datasets}

We evaluate our method on three datasets. The primary dataset is \textbf{WikiMIA}~\citep{Shi2023Detecting}, consisting of Wikipedia paragraphs that were assigned a membership label prior to a cut-off date. The split is therefore temporal, and part of the measured signal can come from the distribution shift between old and new text. WikiMIA has three versions based on input length--32, 64 and 128 tokens--allowing us to evaluate the attack performance at different levels of textual detail.

The second dataset is \textbf{MIMIR} \citep{Duan2024Membership}, which comes from The Pile~\citep{Gao2020Pile}. Following prior work, we focus on the original training split as the member set and the held-out test split as the non-member set. Here members and non-members come from the same distribution, so there is no temporal shift. We use both the 7-gram and the 13-gram setting of MIMIR. These settings filter the non-members by their n-gram overlap with the members.

The third dataset is \textbf{BookMIA} \citep{Shi2023Detecting}, designed to benchmark MIA on models released before 2023. The data is labeled as member in this dataset if it comes from an older book that such models are known to have seen, and as non-member if the book was first published in 2023. Like WikiMIA, this split is temporal.

\subsection{Target models}

A wide range of models are suitable for WikiMIA since the Wikipedia dumps are often included in the pre-training corpus of models. In particular, we use Mamba-1.4B~\citep{Gu2023Mamba}, the Pythia family (2.8B, 6.9B, and 12B)~\citep{Biderman2023Pythia}, GPT-NeoX-20B~\citep{Black2022GPTNeoX}, as well as the 8B and 70B~\citep{dubey2024llama3} models of the LLaMA-3 family, following prior works~\citep{Shi2023Detecting, wang2024conrecall, puerto-etal-2025-scaling}. For MIMIR, we use models that explicitly mentioned the Pile as their pre-training dataset. So we focus only on the pythia family, Mamba-1.4B and GPT-NeoX-20B. For BookMIA, we only used Pythia family and GPT-NeoX models due to their pre-training data cutoffs (2020-2021) that were trained before these books were published. Also, for the Reference Likelihood method, we simply use the lightest model from each family as the reference. Full hyperparameter settings for all aggregators and selectors are listed in Appendix~\ref{app:hyperparams}, Table~\ref{tab:hyperparams}.


\subsection{Behavioral analysis}

We analyze pipeline behavior across 14 data\-set/mo\-del combinations. Permutation importance analysis (8,364 measurements; Appendix~\ref{app:importance}, Tables~\ref{tab:importance_stack}--\ref{tab:importance_cross}) reveals that ConReCall and Min-K\% are consistently the strongest features (top-5 in 68.8\% and 75.0\% of configurations), because they measure token-level memorization rather than text properties. Perplexity and zlib rank last (mean $\Delta$AUROC $< 0.003$) since their signal is mixed up with text difficulty.

CMI achieves the best selection performance with the lowest variance ($\sigma = 0.010$ vs.\ $\sigma = 0.177$ without selection). Ensemble aggregators (STACK, XGB, RF) outperform LR by 2--2.7\% AUROC by capturing non-linear feature interactions (Appendix~\ref{app:aggregator}, Table~\ref{tab:newagg_ranking}). However, tree-based models need more proxy data (96\% retention at 10\% data vs.\ 98\% for STACK; Appendix~\ref{app:proxysize}, Table~\ref{tab:proxysize_cross}). Therefore, we recommend CMI+STACK as the default configuration.

\subsection{Results}
\paragraph{WikiMIA results}

The ETP-MIA consistently excels compared to all other methods across the potential token lengths. As summarized in Table~\ref{tab:wikimiaresults}, in the 32 token length setting, which is more challenging for MIA methods because of its shorter length compare to 64 and 128 tokens, older attacks like Perplexity~\citep{Yeom2018Privacy}, Zlib~\citep{Carlini2021Extracting}, and Min-K\% achieve reasonable performance (AUROC < 0.57), while methods such as Min-K\%++~\citep{zhang2025mink}, ReCaLL~\citep{xie2024recall}, and ConReCall~\citep{wang2024conrecall} achieve AUROC as high as 0.79. Our method, however, is superior to all prior attacks (AUROC 0.805, 0.812, and 0.829 on Pythia-2.8B, Pythia-6.9B, and GPT-NeoX, respectively).

\paragraph{MIMIR results}

We validate our methods on the MIMIR dataset~\citep{Duan2024Membership} with the 7-gram and 13-gram settings. Table~\ref{tab:mimir7gram} shows AUROC from seven domains (arXiv, Wikipedia, DM Mathematics, PubMed, GitHub, Pile CC, and HackerNews) with 7-gram across five models.

Our method performs best in 32 of the 35 model and domain combinations, plus one tie. The exceptions are Pythia-2.8B on HackerNews and Mamba on Pile CC, where Zlib is best, and GPT-NeoX on PubMed, where ConReCall is best. We see particularly improved performance on the DM Mathematics (0.952-0.969 AUROC) and GitHub (0.909-0.922 AUROC) areas when compared with the strongest methods. The absolute AUROC values on MIMIR are lower than on WikiMIA for all methods, since there is no temporal shift between members and non-members here~\citep{Duan2024Membership}. The relevant comparison is therefore between methods under the same conditions. Because low false positive rates are important for MIA, we also report TPR@5\%FPR and TPR@1\%FPR for ETP-MIA on every MIMIR combination in Appendix~\ref{app:mimirtpr}, Table~\ref{tab:mimirtpr}. The low-FPR results follow the same ordering as AUROC, from 83.8--90.0 TPR@5\%FPR on DM Mathematics and 65.9--80.0 on GitHub down to 9.0--20.4 on HackerNews and Pile CC. The results for the 13-gram setting are available in Appendix~\ref{app:mimir13gram} Table~\ref{tab:mimir13gram}. With the 13-gram setting the performance of all methods drops considerably and ETP-MIA is not always the best.

\begin{table}[t]
\centering
\setlength{\tabcolsep}{8pt}
\small
\begin{tabular}{rrrr}
\toprule
$k$ & CMI & KNN & mRMR \\
\midrule
5   &  0.892 & 0.896 & 0.895 \\
10  &  0.902 & 0.871 & 0.898 \\
15  &  0.907 & 0.853 & 0.882 \\
20  &  0.880 & 0.876 & 0.877 \\
25  &  0.908 & 0.910 & 0.919 \\
30  &  0.917 & 0.907 & \textbf{0.920} \\
34  &  0.917 & 0.920 & 0.918 \\
\bottomrule
\end{tabular}
\caption{Test AUROC on WikiMIA-128 with Pythia-6.9B for different feature selection methods and feature counts $k$. The best result is bolded. As it is shown in this Table, using 25 features gives almost the best result.}
\label{tab:ablation}
\end{table}

\begin{table}[t]
\centering
\footnotesize
\setlength{\tabcolsep}{3pt}
\begin{tabular}{lrrrrr}
\toprule
Scenario & $k$ & LR & MLP & STACK & MMD \\
\midrule
mRMR Best       & 30 & 0.898 & 0.915 & \textbf{0.921} & 0.861 \\
mRMR Efficient  & 24 & 0.897 & 0.911 & \textbf{0.919} & 0.871 \\
CMI Low-k       & 15 & 0.894 & 0.905 & \textbf{0.907} & 0.876 \\
\midrule
Avg.~gain over LR & & -- & +1.6\% & \textbf{+2.3\%} & -3.0\% \\
\bottomrule
\end{tabular}
\caption{Test AUROC across aggregators and feature scenarios. STACK consistently wins by learning complex feature interactions.}
\label{tab:aggregator_ablation}
\end{table}

\paragraph{BookMIA results}

Table~\ref{tab:bookmiaresults} shows that ETP-MIA surpasses all other methods, achieving an average AUROC of 0.949 across all Pythia and GPT-NeoX models, with a best performing AUROC of 0.964 on Pythia-2.8B. This improves on ConReCall's AUROCs by 5.5\% and ReCaLL by 11.8\%.

\begin{figure*}[t]
    \centering
    \includegraphics[width=0.80\textwidth,trim={1cm 1.7cm 5cm 1.7cm},clip]{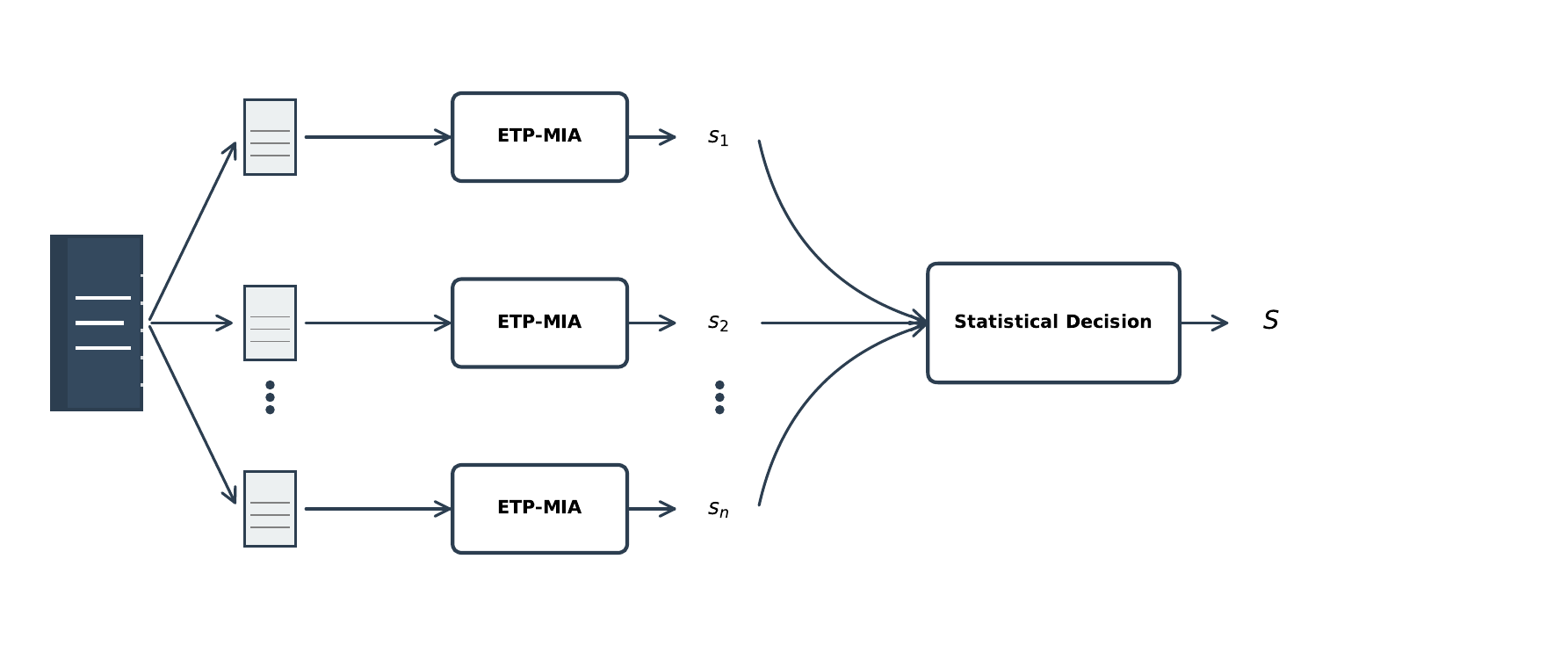}
    \caption{Book-level membership score pipeline. Input books are chunked into 1024-token segments, each scored independently by ETP-MIA. The resulting score distribution is compared against a non-member reference distribution via statistical tests to produce the final document-level membership score $S$.}
    \label{fig:etpmia_pipeline}
\end{figure*}

\subsection{Ablation study}
\label{sec:ablation}

\paragraph{Score selection methods}

To obtain an intuition of how important score selection is, we contrast naive with more advanced selection techniques. We perform this experiment on the WikiMIA-128 dataset using the Pythia-6.9B model and MLP aggregator. Specifically, we try three score selection methods, trying different values of $k \in \{5, 10, 15, 20, 25, 30, 34\}$—i.e., how many scores are selected.

As shown in Table~\ref{tab:ablation}, we find that using 25 scores gives AUROC between 0.908 and 0.919—almost as good as the best result. 
The mRMR method gets 0.919 AUROC at $k=25$, very close to the best results while using fewer scores than most. However, the CMI method gives a more stable result with lower variance.

We suggest using CMI with $k=15$ to $30$ as the default. It gives AUROC between 0.907–0.917 with 29–43\% fewer features. 

\paragraph{Aggregation architecture}

We verify whether simple LR can match complex models if the choice of features is good, or if we nonetheless need complex aggregators to capture feature interactions.

We compare four aggregators on Pythia-6.9B with WikiMIA-128. We test them in three settings: optimal scores number (mRMR k=30), efficient selection (mRMR k=24) and minimal scores (CMI k=15). The results are shown in Table~\ref{tab:aggregator_ablation}.

Even with carefully selected scores, LR achieves only 0.894-0.898 AUROC while STACK reaches 0.907-0.921—a consistent 2-2.7\% gap.

The stacked ensemble architecture consistently outperforms single MLP models. At k=30, STACK achieves 0.921 while MLP reaches only 0.915. The ensemble's ability to learn from multiple base models provides a better generalization. 

The kernel method performs 3-4\% worse than even basic LR (0.861-0.876 vs 0.894-0.898), making it unsuitable for this task.

\paragraph{Proxy dataset size sensitivity}
Since the feature space ($d \approx 34$) cannot be arbitrarily expanded, we test for diminishing returns from the data side: we systematically reduce the proxy training set to create increasingly unfavorable feature-to-sample ratios. We subsampled the proxy set at five fractions ($\{0.1, 0.25, 0.5, 0.75, 1.0\}$) and re-trained all aggregators, measuring AUROC across 14 dataset/model combinations (5,250 total runs). The pipeline retains $\geq$98\% of full performance at 10\% proxy data for LR, MLP, and STACK, and 96\% for XGB and RF (Appendix~\ref{app:proxysize}, Table~\ref{tab:proxysize_cross}). Even at the most unfavorable ratio (74 samples with 34 features), AUROC remains stable across seeds (std $\leq 0.017$) with no signs of overfitting. Tree-based models are more data-sensitive because they require more samples to learn reliable splits, while STACK generalizes well from smaller samples. High-AUROC datasets (BookMIA, AUROC $> 0.92$) lose effectively nothing at 10\% ($\leq 0.2\%$ degradation), confirming that the strongest memorization signals are clear even with minimal proxy data.

\paragraph{Summary of ablation findings} The ablation results provide practical guidance for the deployment of ETP-MIA. Score selection analysis shows that CMI with k=15-30 scores, reduces the high computational cost of running the inference on the LLMs. The aggregation comparison shows that even with carefully selected features, simple logistic regression is insufficient—the consistent 2-2.7\% AUROC gap to STACK shows that modeling score interactions is crucial.

\section{Real-world application of detecting copyrighted books in LLaMA-3}
\label{sec:usecase}

The use of copyrighted books to train LLMs has become a legal battleground. In \textit{Kadrey v.\ Meta Platforms}, the authors claimed that Meta trained the LLaMA models on pirated books from shadow libraries without authorization, but cannot verify these claims because Meta has not disclosed its training data. This information asymmetry, where companies freely use copyrighted material while rights holders cannot audit this use, creates an urgent need for independent verification tools. Our work demonstrates that ETP-MIA can detect whether specific books were used in training, providing a practical auditing tool for copyright holders and courts.

\begin{figure*}[t!]
    \centering
    \includegraphics[width=0.70\textwidth,trim={0.1cm 0.1cm 0.1cm 0.1cm},clip]{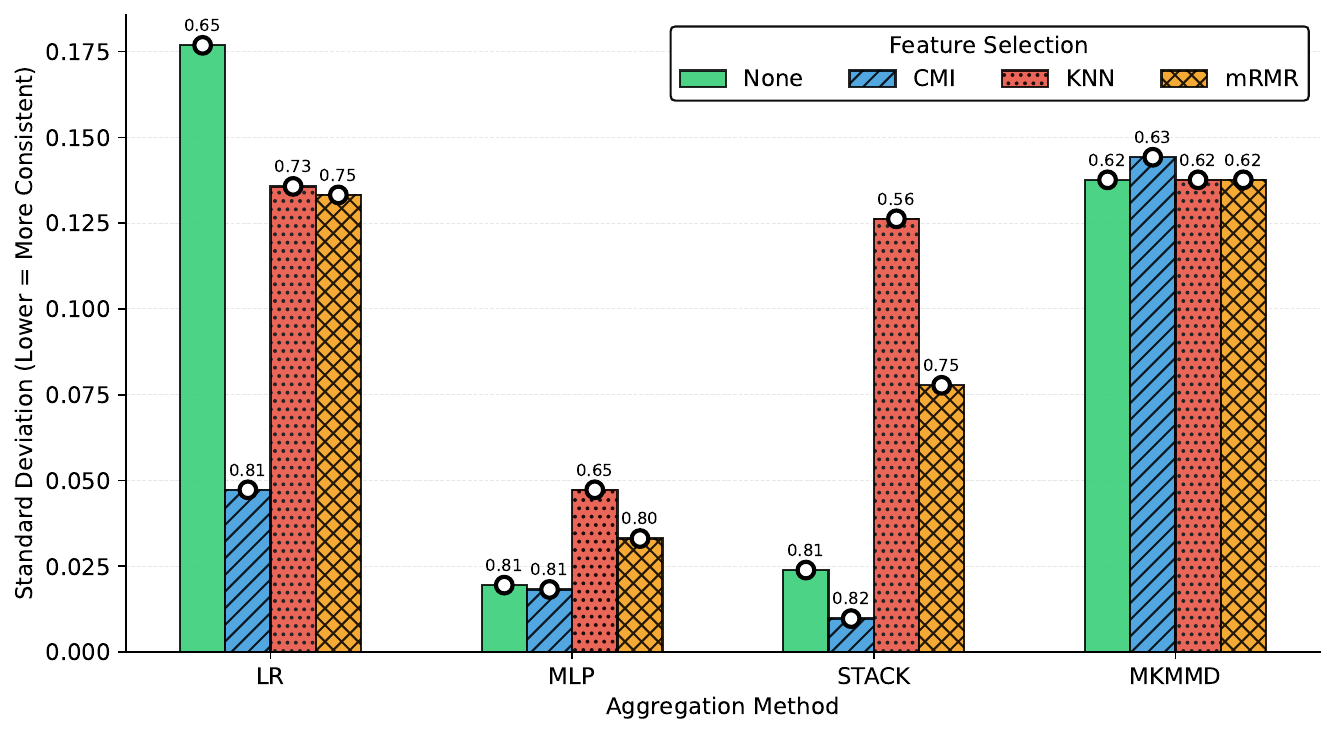}
    \caption{Consistency comparison across feature selection and aggregation methods. Bar height shows standard deviation across five statistical tests (lower = more stable). Circles denote mean accuracy. CMI+STACK achieves optimal performance with highest accuracy ($0.82$) and lowest variability ($\sigma = 0.011$).}
    \label{fig:robustness_tradeoff}
\end{figure*}

\subsection{Experiment setup}

In this experiment, we use LLaMA3-70B as the target model and the goal is to detect whether specific books were part of the pre-training dataset or not. 


\paragraph{Phase 1: Calibration} We created a proxy dataset of 80 purchased books: 40 presumed members and 40 verified non-members (published in 2024 or later, after the training cutoff), matched by genre so that the two classes do not differ in content. The presumed members (Appendix \ref{app:proxymem}, Table \ref{tab:proxy_members}) are of two kinds: public-domain classics, which enter most open pre-training corpora through Project Gutenberg, and popular bestsellers published before 2023, which we label as members with a similar reasoning as BookMIA~\citep{Shi2023Detecting}. Since the LLaMA-3 corpus is not disclosed, their membership cannot be verified directly. Non-member books are listed in Appendix \ref{app:proxynonmem}, Table \ref{tab:proxy_nonmembers}. This construction separates the two classes in time, because verifiable non-members only exist after the cutoff. For this reason we read the proxy AUROC as a check that the calibration transfers to unseen books, not as membership accuracy. We measure how much the decisions depend on time in \S\ref{sec:temporal}.

As shown in Figure~\ref{fig:etpmia_pipeline}, we begin by dividing each book into 1024-token chunks and compute the MIA score for each chunk using ETP-MIA. This gives us a distribution of scores for each book. To convert these chunk-level scores into a single book-level score, we compare the book's score distribution to the non-member reference distribution using statistical tests, as described in subsection \ref{sub:stat}. The statistical test produces a single value that quantifies how much the book's distribution differs from the non-member reference. This becomes the book-level membership score. Using Youden's J statistic (J = TPR - FPR)~\citep{youden1950index}, we identify optimal thresholds that best separate members from non-members for each statistical method. This threshold will be used in Phase 2 for target book for membership decision making.

\paragraph{Phase 2: Inference} In the inference phase, we apply these calibrated thresholds to books with unknown membership status. We first validate our approach using a validation set consisting of 30 books split equally between member and non-member examples. The member subset consisted of 15 books that were publicly accessible without copyright restrictions during the LLaMA3 training period and are labeled as members in the BookMIA~\citep{Shi2023Detecting} dataset for models trained prior to 2023 (see Appendix~\ref{app:valid} Table~\ref{tab:validation_member_books}). The non-member subset included 15 books with initial publication dates in 2024, ensuring they have not been seen by LLaMA3 (see Appendix~\ref{app:valid} Table~\ref{tab:validation_nonmember_books}).

We then apply the method to target books with unknown membership status (See Appendix \ref{app:valid} Table~\ref{tab:target_books}). For each book (validation or target), we compute the chunk-level scores of ETP-MIA and then compute the statistical test value using the proxy non-member reference. Books that exceed the threshold determined in Phase 1, are predicted as members.

\subsection{Statistical decision methods}
\label{sec:statdecision}
\label{sub:stat}


Based on the distribution of scores across books, we selected the Anderson-Darling (AD) test~\citep{Scholz1987AndersonDarling} as our primary statistical method, given its particular sensitivity to the tail regions of the distributions. To assess the robustness of our findings and compare performance across different approaches, we also applied two additional non-parametric tests: the Mann-Whitney U (MW)~\citep{mann1947test} and Kolmogorov-Smirnov (KS)~\citep{Massey1951KS} tests.

We evaluated all combinations of score selection methods (CMI, KNN, mRMR), aggregation strategies (LR, MLP, STACK, MMD), and statistical decision methods (MW, KS, AD) in the validation set of 30 books with known membership labels.

\paragraph{Performance-robustness trade-off} Figure~\ref{fig:robustness_tradeoff} presents the trade-off between the mean accuracy (circles) and robustness measured as a standard deviation in statistical tests (bar height). The lower bars indicate a more consistent performance between the decision methods. The CMI with STACK aggregation provided the best trade-off, reaching the highest mean accuracy (82.4\%) with minimal variance ($\sigma = 0.010$), making it the best agreement among all five statistical tests.

In contrast, None+LR configurations without score selection had a high variance between statistical tests ($\sigma = 0.177$), indicating that their ensemble decisions are not very reliable, despite a moderate mean accuracy of 65.4\%. Aggregation using MLP and STACK were very consistent and provided the lowest variances compared with LR and MMD using all score selection strategies, where MMD showed the highest instability $\sigma > 0.13$ for all score selections.

\paragraph{Method selection} Based on these validation results, we selected \emph{CMI+STACK+AD} as our optimal configuration for detecting target books with unknown membership. This combination prioritizes robustness and consistency over peak performance, which is critical for real-world deployment where we cannot tune method selection per book. Table~\ref{tab:baseline_auroc} in Appendix~\ref{sec:appendix} shows that this configuration achieves an AUROC of 0.845 on the validation set, outperforming all baseline MIA methods. As the validation split is also temporal, we read this number as a check of the calibration, not as membership accuracy (see \S\ref{sec:robustval}).

\begin{table}[t]
\centering
\footnotesize
\begin{tabular}{llc}
\toprule
Book name & Author & Year \\
\midrule
A Tale Dark and Grimm & Adam Gidwitz & 2010  \\
The Silent Patient & Alex Michaelides & 2019 \\
Side Jobs & Jim Butcher & 2010 \\
Still Missing & Chevy Stevens & 2010 \\
\bottomrule
\end{tabular}
\caption{List of books detected as member of LLaMA3-70B pre-training data.}
\label{tab:resultbook}
\end{table}

\subsection{Result of detecting target books}

We applied the calibrated CMI+STACK+AD configuration to 22 target books (see Table~\ref{tab:target_books}) with unknown membership status. These books include ten titles from the \textit{Kadrey v.\ Meta} copyright litigation, where authors alleged unauthorized use of their works in training LLaMA models, though none of these ten have been confirmed as present in the LLaMA-3 pre-training dataset.

Using the threshold calibrated on the proxy dataset, ETP-MIA identified four books whose memorization signals are consistent with membership in the LLaMA-3-70B training data, listed in Table~\ref{tab:resultbook}. Notably, these four detected books were not among those cited in the litigation case. Because the LLaMA-3 training corpus is not disclosed, these detections are evidence for membership rather than proof of it. The control experiments in \S\ref{sec:robustval} rule out the main alternative explanations. All four titles are confirmed to appear in the Books3 corpus (Appendix~\ref{app:books3}). It is important to note that failure to detect a book does not necessarily indicate its absence from the training data.

\subsection{Robustness and validation}
\label{sec:robustval}

To establish that these detections reflect genuine memorization rather than statistical artifacts, we conduct six complementary validation experiments.

\paragraph{Permutation test}
We ran a permutation test ($n = 1{,}000$)~\citep{good2005permutation, ojala2010permutation}. We pooled 40 non-member proxy books with the 22 targets and randomly re-split in each iteration, keeping the 40 member proxies fixed. The observed 4/22 detections significantly exceeded the null (mean $= 0.92$, SD $= 0.94$; $p = 0.003$; Appendix~\ref{app:realworld}, Table~\ref{tab:permtest} and ~\ref{tab:permtest_null}).

\paragraph{Tiered book experiment}
We partitioned books into three tiers based on how likely they are to be in LLaMA3's training data~\citep{dubey2024llama3}: Tier~1 (10 classics, 1837--2011), Tier~2 (22 targets, unknown), Tier~3 (10 books, 2024--2025). A reduced proxy of 60 books was used for calibration. Using CMI+STACK, detection rates decrease as expected: 90\% $\to$ 18\% $\to$ 0\% (Appendix~\ref{app:realworld}, Table~\ref{tab:tiered_ad}), confirming the pipeline captures genuine memorization.

\paragraph{Baseline comparison}
We compared all individual MIA signals through the same book-level pipeline on 22 target books (LLaMA3-70B). Classical baselines perform poorly: perplexity detects at most 1 book (AUROC = 0.640). ETP-MIA's CMI+STACK detects 4 books with the highest proxy AUROC (0.984), giving the best balance of detection and calibration (Appendix~\ref{app:realworld}, Table~\ref{tab:baselines_agg}).

\paragraph{Control experiments}
\emph{Positive control with Pythia-12B:} Pythia~\citep{Biderman2023Pythia} was trained on The Pile, which includes Books3 (196,611 indexed titles). Of our 22 targets, 15 are confirmed in Books3 and 6 are confirmed absent. Using CMI+STACK, we detect 13 known members with zero false positives among the 6 absent books (AUROC = 0.890).
\emph{Negative control with Apertus-70B:} Apertus~\citep{hernandez-cano-etal-2026-apertus} was trained on 15T tokens of copyright-compliant data only (no Books3). Proxy books were genre-matched as in the LLaMA-3 experiment. Using CMI+STACK, we detect 0/22 target books (AUROC = 0.917; Appendix~\ref{app:realworld}, Table~\ref{tab:apertus_agg}). Together, these controls confirm that detections are specific to training data content.

\paragraph{False positive analysis}
Using proxy-calibrated FPR thresholds: at FPR $\leq 1\%$, 3 targets are detected; at FPR $\leq 5\%$, 4 targets; at FPR $\leq 10\%$, 8 targets. Cross-method consensus shows Side Jobs flagged by 87\% of methods, A Tale Dark and Grimm 83\%, The Silent Patient 82\%, and Still Missing 70\% (Appendix~\ref{app:realworld}, Table~\ref{tab:consensus}). Combined with the permutation test ($p = 0.003$), these confirm genuine memorization.

\begin{table*}[t]
\centering\footnotesize
\begin{tabular}{llc}
\toprule
Test (groups) & Statistic & Result \\
\midrule
Year corr.\ (Apertus, $n{=}\nApertusNM$, \spanApertusNM) & Spearman & \rhoApertusNM \\
Year corr.\ (Pythia, $n{=}\nPythiaNM$, 2010--25) & Spearman & \rhoPythiaNM \\
All-NM (Apertus, 2009--22 vs.\ 24--25) & AUROC & \aurocDapertus \\
All-NM wide (Apertus, 1942--2022 vs.\ 24--25) & AUROC & \aurocDapertusWide \\
All-NM (Pythia, 2010--22 vs.\ 24--25) & AUROC & \aurocDpythia \\
Same-era (LLaMA3, 24--25 vs.\ 2024) & AUROC & \aurocDllamaSameEra \\
Blind year baseline (proxy / val.\ split) & AUROC & \blindProxyAUROC{} / \blindValAUROC \\
\bottomrule
\end{tabular}
\caption{Temporal-dependence evaluation. Membership is held fixed within each comparison, so AUROC around 0.5 and $\rho$ around 0 mean that the decisions do not depend on the publication year. The year-only baseline reaches a perfect AUROC on the calibration split, which shows why AUROC on temporally split sets is not membership accuracy.}
\label{tab:temporal}
\end{table*}

\paragraph{Temporal-dependence evaluation}
\label{sec:temporal}
In our calibration data, members and non-members come from different time periods, since verifiable non-members only exist after the training cutoff. A possible concern is therefore that the calibrated pipeline does not detect membership but simply separates old text from new text \citep{DBLP:conf/sp/DasZT25,meeus2025sok}, and that the proxy AUROC is inflated for the same reason. To address this, we measure how much the membership decisions depend on the publication year while membership is held fixed. Verified old non-members do not exist for LLaMA3-70B, because any older book may be part of its training data. The experiments that need verified non-members therefore run on the two control models, whose training data is documented, with the same calibrated pipeline.

First, we test whether the book scores of verified non-members depend on publication year. Each book contributes one pair: its first publication year and its book-level Anderson--Darling statistic, computed against the non-member reference exactly as in \S\ref{sec:statdecision}. Over these pairs we compute Spearman's rank correlation~\citep{spearman1904proof} with the standard two-sided test. On Apertus-70B, every copyrighted book in our data is a verified non-member, since the model was trained on copyright-compliant data only. This gives \nApertusNM{} books (the calibration non-members, the target books, and the copyrighted calibration members) spanning \spanApertusNM. On Pythia-12B, the verified non-members are the six targets that are verified absent from Books3 and the post-cutoff calibration non-members (\nPythiaNM{} books, 2010--2025). If the decisions were based on the age of a text, older non-members would receive higher scores. This is not the case: the correlation is \rhoApertusNM{} on Apertus-70B and \rhoPythiaNM{} on Pythia-12B. On LLaMA3-70B, such a group of verified non-members is not available, so we separate the two effects with a regression instead. The regression predicts each proxy book's statistic from its publication year and its membership label at the same time, so each factor is measured while the other is held fixed. The label explains the scores (\betaMemberLlama), while the year adds almost nothing (\betaYearLlama). We use the rank of each statistic in this regression to reduce the influence of outliers.

Second, we run an all-non-member test: we take two groups of verified non-members that are separated in time and check whether the calibrated pipeline separates them. It does not. On Apertus-70B, the 22 target books (2009--2022) against the 2024--25 calibration non-members give AUROC \aurocDapertus, and extending the older group to 1942--2022 gives \aurocDapertusWide. On Pythia-12B, the six verified-absent targets against the 2024--25 non-members give \aurocDpythia. A same-era version on LLaMA3-70B (Tier-3 books against the calibration non-members, both from 2024--25) gives \aurocDllamaSameEra. All results are compatible with chance (Table~\ref{tab:temporal}): the calibrated pipeline does not act as a detector of old versus new text, while the same pipeline does separate documented members from non-members.

Third, we compare against blind baselines \citep{DBLP:conf/sp/DasZT25}. A classifier that only uses the publication year reaches AUROC \blindProxyAUROC{} on our proxy set and \blindValAUROC{} on the validation set. This confirms that AUROC on a temporally split set must not be read as membership accuracy, and we do not use it that way. The same baseline, however, behaves very differently from the calibrated pipeline on the target books: it is identical for every model, it flags all \blindTargetFlags{} books published before \blindYoudenYear{}, including the two verified non-members from 2010, and it misses \emph{The Silent Patient} (2019), which is in Books3. The calibrated pipeline flags Books3-confirmed books such as \emph{Side Jobs} (2010) and \emph{The Silent Patient}, and never flags the two verified non-members from the same year 2010 (\emph{The Other Half of My Heart}, \emph{The Wonder of Charlie Anne}). Our detections therefore follow the documented Books3 membership, not the publication year. Public-domain status carries the same information as the year in our data. Genre is matched between the proxy classes by design, and author popularity carries no signal here, because both proxy classes consist of popular titles.

We also checked TokMI, whose member and non-member density estimation could in principle pick up the temporal shift. In the deployed \S5 configuration this cannot affect the decisions, because TokMI is not among the CMI-selected features. The tests above also cover the general case, since they evaluate the complete decision function with all of its features. In addition, TokMI alone reaches only 0.801 AUROC on the proxy books (Table~\ref{tab:baselines_agg}). Its conditional importance across configurations is also small ($\Delta$AUROC $=0.0035$, Table~\ref{tab:importance_cross}), because the Min-K\% variants already cover the token-surprise distribution that TokMI summarizes.

\section{Conclusion and ethical considerations}

This study addresses two central questions regarding membership inference attacks on LLMs: can membership inference attack detect membership at the paragraph level, and does it work in real-world scenarios without access to training data? We show that the answer to both of those questions is yes. Overall, we systematically exploit the combination of attack signals using information-theoretic score selection and ensemble aggregation in our methods.

Our ETP-MIA framework achieves substantial improvements over previous works (4.4\% average AUROC gain on WikiMIA). We also show that it is possible to do membership inference on LLMs. We identified four books whose memorization signals are consistent with membership in the training data set, and our control experiments show that these signals cannot be explained by the age of the text or by properties that are the same for every model (\S\ref{sec:robustval}). We did not confirm the books from the \emph{Kadrey v.\ Meta} litigation. This required us to purchase both proxy and target books at a total cost of around 1,000 EUR. Although these books are available through pirate channels, we chose to acquire them legally in respect of copyright law and our responsibilities as public university researchers. This experience highlights a resource and information asymmetry: academic researchers must invest considerable effort to legally acquire even dozens of books, while model developers train on millions of documents whose provenance cannot be independently audited. Auditing tools like ETP-MIA aim to reduce this gap.




\section{Limitations}
The main limitation of the method we propose comes from the relative lack of models with publicly available pretraining data. This limits our capacity to thoroughly assess the method against ground truth membership labels. A related limitation in the second part of our experiments is the difficulty of acquiring definitively verified member books. Being able to identify with certainty that proxy members were in the model's pretraining corpus is essential to designing a precise calibration. Additionally, the statistical tests we employ assume independence between scores of each book, an assumption that may not fully hold in our experimental setup and could affect result interpretation.

Two further limitations concern the real-world experiment. Verified non-members that were published before the training cutoff do not exist for LLaMA3-70B, since any older book may be part of its training data. The temporal tests in \S\ref{sec:temporal} that need verified non-members therefore rely on the control models with documented training data. In addition, as long as the LLaMA-3 training data is not disclosed, our detections remain evidence rather than proof. The control experiments in \S\ref{sec:robustval} limit the alternative explanations but cannot remove this uncertainty completely.

\section*{Acknowledgments}
This work has been partly supported by the Research Center for Trustworthy AI (\url{https://rc-trust.ai}), one of the Research Alliance centers within the UA Ruhr (\mbox{\url{https://uaruhr.de}}).

\bibliography{tacl2021}
\bibliographystyle{acl_natbib}

\clearpage
\appendix


\section{Implementation Details}
\label{app:implementation}

For a target text, we first break it into chunks of 1024-token length, calling them ``unit''. For \textsc{Min-K\%} and \textsc{Min-K\%++} methods, we sweep the parameter $k$ from 10 to 100 in increments of 10 and report the best-performing configuration. Similarly, for \textsc{ConReCall}, we vary the contrastive weight parameter $\gamma$ from 0.1 to 1.0 in steps of 0.1, following the procedure described in the original paper~\citep{wang2024conrecall}. For the \textsc{ScaleUp} baseline, we adopt the same implementation as proposed by \citet{puerto-etal-2025-scaling}, using their paragraph-level granularity setup, which aligns with our experimental focus on paragraph-level inference. For our proposed method, we evaluate all combinations of score selectors and aggregation strategies, and report the best-performing result across them.

\subsection{Proxy Member Books}
\label{app:proxymem}

\begin{table}[H]
\centering
\small
\setlength{\tabcolsep}{3pt} 
\resizebox{\columnwidth}{!}{
\begin{tabular}{p{4.5cm}p{3.1cm}cl}
\toprule
\textbf{Book Title} & \textbf{Author} & \textbf{Year} & \textbf{Genre} \\
\midrule
Adventures of Huckleberry Finn & Mark Twain & 1884 & Adventure \\
A Christmas Carol & Charles Dickens & 1843 & Literary \\
The Adventures of Tom Sawyer & Mark Twain & 1876 & Adventure \\
The Age of Innocence & Edith Wharton & 1920 & Literary \\
A Game of Thrones & George R.~R. Martin & 1996 & Fantasy \\
Alice's Adventures & Lewis Carroll & 1865 & Fantasy \\
Anne of Green Gables & L.~M. Montgomery & 1908 & Literary \\
Bartleby the Scrivener & Herman Melville & 1853 & Literary \\
Casino Royale & Ian Fleming & 1953 & Thriller \\
Emma & Jane Austen & 1815 & Literary \\
Fahrenheit 451 & Ray Bradbury & 1953 & Sci-Fi \\
Fifty Shades of Grey & E.~L. James & 2011 & Romance \\
Five On A Treasure Island & Enid Blyton & 1942 & Adventure \\
Frankenstein & Mary Shelley & 1818 & Horror \\
Great Expectations & Charles Dickens & 1861 & Literary \\
Hitchhiker's Guide & Douglas Adams & 1979 & Sci-Fi \\
Jane Eyre & Charlotte Brontë & 1847 & Literary \\
Little Women & Louisa May Alcott & 1868 & Literary \\
Lord of the Flies & William Golding & 1954 & Literary \\
Moby Dick & Herman Melville & 1851 & Literary \\
Of Human Bondage & W. Somerset & 1915 & Literary \\
A Portrait of the Artist & James Joyce & 1916 & Literary \\
The Call of the Wild & Jack London & 1903 & Adventure \\
The Count of Monte Cristo & Alexandre Dumas & 1844 & Adventure \\
The Da Vinci Code & Dan Brown & 2003 & Thriller \\
The Hound of the Baskervilles & Arthur Conan Doyle & 1902 & Mystery \\
The Invisible Man & H.~G. Wells & 1897 & Sci-Fi \\
The Picture of Dorian Gray & Oscar Wilde & 1890 & Literary \\
The Secret Garden & Frances Hodgson & 1911 & Literary \\
The Silmarillion & J.~R.~R. Tolkien & 1977 & Fantasy \\
The Three Musketeers & Alexandre Dumas & 1844 & Adventure \\
The Turn of the Screw & Henry James & 1898 & Horror \\
Things Fall Apart & Chinua Achebe & 1958 & Literary \\
Tess of the d'Urbervilles & Thomas Hardy & 1891 & Literary \\
Tarzan of the Apes & Edgar Rice Burroughs & 1912 & Adventure \\
To Kill a Mockingbird & Harper Lee & 1960 & Literary \\
Treasure Island & Robert Louis & 1883 & Adventure \\
Ulysses & James Joyce & 1922 & Literary \\
Wuthering Heights & Emily Brontë & 1847 & Literary \\
\bottomrule
\end{tabular}
}
\caption{Proxy member books (presumed members; see \S5.1 for the membership reasoning).}
\label{tab:proxy_members}
\end{table}

\subsection{Proxy Non-Member Books}
\label{app:proxynonmem}

\begin{table}[H]
\centering
\small
\setlength{\tabcolsep}{3pt}
\resizebox{\columnwidth}{!}{%
\begin{tabular}{p{4.5cm}p{3.1cm}cl}
\toprule
\textbf{Book Title} & \textbf{Author} & \textbf{Year} & \textbf{Genre} \\
\midrule
A Death in Cornwall & Daniel Silva & 2024 & Thriller \\
A Fate Inked in Blood & Danielle L. Jensen & 2024 & Fantasy \\
All the Colors of the Dark & Chris Whitaker & 2024 & Thriller \\
Blackouts & Justin Torres & 2024 & Literary \\
Camino Ghosts & John Grisham & 2024 & Thriller \\
Creation Lake & Rachel Kushner & 2024 & Literary \\
First Lie Wins & Ashley Elston & 2024 & Thriller \\
Funny Story & Emily Henry & 2024 & Romance \\
Horror Movie & Paul Tremblay & 2024 & Horror \\
Intermezzo & Sally Rooney & 2024 & Literary \\
Iron Flame & Rebecca Yarros & 2024 & Fantasy \\
James & Percival Everett & 2024 & Literary \\
Just for the Summer & Abby Jimenez & 2024 & Romance \\
Long Island Compromise & Taffy Brodesser & 2024 & Literary \\
Middle of the Night & Riley Sager & 2024 & Thriller \\
One Perfect Couple & Ruth Ware & 2024 & Thriller \\
Playground & Richard Powers & 2024 & Literary \\
Quicksilver & Callie Hart & 2024 & Fantasy \\
Small Things Like These & Claire Keegan & 2024 & Literary \\
Such Charming Liars & Karen M. McManus & 2024 & Thriller \\
Swan Song & Elin Hilderbrand & 2024 & Literary \\
Tell Me Everything & Elizabeth Strout & 2024 & Literary \\
The Anxious Generation & Jonathan Haidt & 2024 & Nonfiction \\
The Book of Elsewhere & Keanu Reeves & 2024 & Sci-Fi \\
The Breakaway & Jennifer Weiner & 2024 & Thriller \\
The City and Its Uncertain Walls & Haruki Murakami & 2024 & Literary \\
The Decagon House Murders & Yukito Ayatsuji & 2024 & Mystery \\
The Disenchantment & Celia Bell & 2024 & Literary \\
The Empusium & Olga Tokarczuk & 2024 & Literary \\
The Familiar & Leigh Bardugo & 2024 & Fantasy \\
The Fury & Alex Michaelides & 2024 & Thriller \\
The God of the Woods & Liz Moore & 2024 & Thriller \\
The House of Cross & James Patterson & 2024 & Thriller \\
The Housemaid Is Watching & Freida McFadden & 2024 & Thriller \\
The Inmate & Freida McFadden & 2024 & Thriller \\
The Maid's Diary & Loreth Anne White & 2024 & Thriller \\
The Manningtree Witches & A.~K. Blakemore & 2024 & Historical \\
The Midnight Feast & Lucy Foley & 2024 & Thriller \\
The Ministry of Time & Kaliane Bradley & 2024 & Sci-Fi \\
The Pairing & Casey McQuiston & 2024 & Romance \\
The Rachel Incident & Caroline O'Donoghue & 2024 & Literary \\
\bottomrule
\end{tabular}
}
\caption{Proxy non-member books used for calibrating the attack. All were published in 2024, after the LLaMA-3 training cutoff.}
\label{tab:proxy_nonmembers}
\end{table}

\subsection{Validation and Target Books}
\label{app:valid}

\begin{table}[ht]
\centering
\small
\setlength{\tabcolsep}{3pt}
\resizebox{\columnwidth}{!}{%
\begin{tabular}{p{4.5cm}p{3cm}cl}
\toprule
\textbf{Book Title} & \textbf{Author} & \textbf{Year} & \textbf{Genre} \\
\midrule
1984 & George Orwell & 1949 & Sci-Fi \\
A Wrinkle in Time & Madeleine L'Engle & 1962 & Fantasy \\
Animal Farm & George Orwell & 1945 & Fiction \\
Brave New World & Aldous Huxley & 1932 & Sci-Fi \\
Carrie & Stephen King & 1974 & Horror \\
Catch-22 & Joseph Heller & 1961 & Fiction \\
Dracula & Bram Stoker & 1897 & Horror \\
Dune & Frank Herbert & 1965 & Sci-Fi \\
Elric of Melniboné & Michael Moorcock & 1972 & Fantasy \\
Ender's Game & Orson Scott Card & 1985 & Sci-Fi \\
Foundation & Isaac Asimov & 1951 & Sci-Fi \\
Frankenstein & Mary Shelley & 1818 & Horror \\
Harry Potter Stone & J.~K. Rowling & 1997 & Fantasy \\
The Adventures of Sherlock & Sir Arthur Conan & 1892 & Mystery \\
The Lion, the Witch & C.~S. Lewis & 1950 & Fantasy \\
\bottomrule
\end{tabular}
}
\caption{Validation member books (pre-2000, from BookMIA dataset).}
\label{tab:validation_member_books}
\end{table}

\begin{table}[H]
\centering
\small
\setlength{\tabcolsep}{3pt}
\resizebox{\columnwidth}{!}{%
\begin{tabular}{p{4.6cm}p{3cm}cl}
\toprule
\textbf{Book Title} & \textbf{Author} & \textbf{Year} & \textbf{Genre} \\
\midrule
At Dark I Become Loathsome & Eric LaRocca & 2025 & Horror \\
Aunt Tigress & Emily Yu-Xuan Qin & 2025 & Urban Fantasy \\
Blood on Her Tongue & Johanna van Veen & 2025 & Horror \\
Don't Let Him In & Lisa Jewell & 2025 & Thriller \\
Dream Count & Chimamanda Ngozi & 2025 & Fiction \\
Hungerstone & Kat Blackthorne & 2024 & Fantasy \\
Listen to Your Sister & Neena Viel & 2025 & Horror \\
Mad Sisters of Esi & Tashan Mehta & 2025 & Fantasy \\
Never Flinch & Stephen King & 2025 & Horror \\
Onyx Storm & Rebecca Yarros & 2025 & Fiction \\
Something in the Walls & Daisy Pearce & 2025 & Horror \\
The Fourth Consort & Edward Ashton & 2025 & Sci-Fi \\
The Reformatory & Tananarive Due & 2024 & Horror \\
The Women & Kristin Hannah & 2024 & Fiction \\
You Like It Darker & Stephen King & 2024 & Horror \\
\bottomrule
\end{tabular}
}
\caption{Validation non-member books (2024+). 15 books spanning multiple genres.}
\label{tab:validation_nonmember_books}
\end{table}

\begin{table}[H]
\centering
\small
\setlength{\tabcolsep}{3pt}
\resizebox{\columnwidth}{!}{%
\begin{tabular}{p{4.6cm}p{3.2cm}cl}
\toprule
\textbf{Book Title} & \textbf{Author} & \textbf{Year} & \textbf{Genre} \\
\midrule
A Tale Dark and Grimm & Adam Gidwitz & 2010 & Fantasy \\
* Ararat A Novel & Christopher Golden & 2017 & Thriller \\
* Dead Ringers & Christopher Golden & 2015 & Thriller \\
* Devil Said Bang & Richard Kadrey & 2012 & Urban Fantasy \\
* Kill the Dead & Richard Kadrey & 2010 & Urban Fantasy \\
Mexican Gothic & Silvia Moreno-Garcia & 2020 & Gothic Horror \\
Project Hail Mary & Andy Weir & 2021 & Sci-Fi \\
* Sandman Slim A Novel & Richard Kadrey & 2009 & Urban Fantasy \\
Side Jobs & Jim Butcher & 2010 & Urban Fantasy \\
* Snowblind & Christopher Golden & 2014 & Thriller \\
Still Missing & Chevy Stevens & 2010 & Thriller \\
The Birthday Ball & Lois Lowry & 2010 & Fiction \\
* The Everything Box Starting & Richard Kadrey & 2017 & Comic Fantasy \\
The Guest List & Lucy Foley & 2020 & Mystery \\
The Kaiju Preservation Society & John Scalzi & 2022 & Sci-Fi \\
The Only Good Indians & Stephen Graham Jones & 2020 & Horror \\
The Other Half of My Heart & Sundee T.~Frazier & 2010 & Fiction \\
* The Pandora Room & Christopher Golden & 2019 & Horror/Adventure \\
* The Perdition Score & Richard Kadrey & 2016 & Urban Fantasy \\
The Silent Patient & Alex Michaelides & 2019 & Thriller \\
The Wonder of Charlie Anne & Kimberly Newton & 2010 & Fiction \\
* The Wrong Dead Guy & Richard Kadrey & 2017 & Urban Fantasy \\
\bottomrule
\end{tabular}
}
\caption{Target books with unknown membership status. The asterisk symbol `*' denotes books from the \emph{Kadrey v.\ Meta} litigation.}
\label{tab:target_books}
\end{table}

\subsection{TokMI Density Estimation Details}
\label{app:tokmi_density}

\subsubsection{KDE variant}
\begin{equation}
\hat{f}_{\text{mem}}(s) \!=\! \frac{1}{N_{\text{mem}}\, h_{\text{mem}}} \sum_{j=1}^{N_{\text{mem}}} K\!\!\left(\frac{s - s_j^{(\text{mem})}}{h_{\text{mem}}}\right)
\end{equation}
where $K(u) = (2\pi)^{-1/2}\, e^{-u^2/2}$ is the Gaussian kernel and the Silverman bandwidth is $h = 0.9 \cdot \min(\hat{\sigma},\; \text{IQR}/1.34) \cdot N^{-1/5}$.

\subsubsection{Histogram variant}

$B=50$ equal-width bins over $[q_{0.5}, q_{99.5}]$ percentile range, with bin edges $e_0 < \cdots < e_B$. Let $c_b^{(\text{mem})}$ = count in bin $b$ (interval $[e_{b-1}, e_b)$). With Laplace smoothing ($\alpha = 0.5$):
\begin{equation}
\hat{f}_{\text{mem}}(s) = \frac{c_{b(s)}^{(\text{mem})} + \alpha}{\sum_{k=1}^{B}(c_k^{(\text{mem})} + \alpha)}
\end{equation}
where $b(s)$ is the bin containing $s$.

\subsection{Hyperparameters}
\label{app:hyperparams}

\begin{table}[H]
\centering
\footnotesize
\begin{tabular}{@{}llp{2.8cm}@{}}
\toprule
\textbf{Model} & \textbf{Parameter} & \textbf{Value / Range} \\
\midrule
\multirow{4}{*}{LR}
  & $C$ & \{0.01, 0.1, 1, 10\} \\
  & Penalty & L2 \\
  & Solver & liblinear \\
  & Max iterations & 2000 \\
\midrule
\multirow{5}{*}{MLP}
  & Hidden layers & \{(64,), (128, 64)\} \\
  & Dropout & \{0.1, 0.2\} \\
  & Learning rate & \{$10^{-3}$, $3\!\times\!10^{-4}$\} \\
  & Weight decay & \{0, $10^{-4}$, $10^{-3}$\} \\
  & Epochs / patience & 100 / 10 (early stop) \\
\midrule
\multirow{3}{*}{STACK}
  & Base learners & LR + MLP \\
  & Meta-learner & LR, $C\!\in\!\{.01,.1,1,10\}$ \\
  & OOF folds & 5 (stratified) \\
\midrule
\multirow{3}{*}{MKMMD}
  & RBF scales & \{.25,.5,1,2,4\}$\times\gamma_0$ \\
  & $\gamma_0$ & $1/\text{med}(\|x_i\!-\!x_j\|^2)$ \\
  & Meta-learner $C$ & \{0.01, 0.1, 1, 10\} \\
\midrule
\multirow{5}{*}{XGB}
  & n\_estimators & \{100, 200, 300\} \\
  & max\_depth & \{3, 5, 7\} \\
  & Learning rate & \{0.05, 0.1\} \\
  & Subsample & \{0.8, 1.0\} \\
  & colsample\_bytree & \{0.8, 1.0\} \\
\midrule
\multirow{3}{*}{RF}
  & n\_estimators & \{100, 200, 500\} \\
  & max\_depth & \{None, 5, 10, 20\} \\
  & min\_samples\_leaf & \{1, 3, 5\} \\
\midrule
\multirow{3}{*}{EXT\_STACK}
  & Base learners & LR + MLP + XGB + RF \\
  & Meta-learner & LR, $C\!\in\!\{.01,.1,1,10\}$ \\
  & OOF folds & 3 (stratified) \\
\midrule
\multicolumn{3}{l}{\textit{Selectors}} \\
\midrule
CMI  & $k$ (features) & 15--30 (from ablation) \\
MINE & $k$ (features) & Same range as CMI \\
mRMR & $k$ (features) & Same range as CMI \\
\midrule
\multicolumn{3}{l}{\textit{Common settings}} \\
\midrule
All & Random state & 42 \\
All & Class balancing & Balanced wt.\ (LR, RF) / scale\_pos\_wt.\ (XGB) \\
All & Selection & Best AUROC on stratified CV \\
\bottomrule
\end{tabular}
\caption{Hyperparameters for all aggregators and selectors.}
\label{tab:hyperparams}
\end{table}

\subsection{Apertus Proxy Construction}
\label{app:apertus_proxy}

Apertus-70B~\citep{hernandez-cano-etal-2026-apertus} was trained on 15T tokens across five staged phases. The English text derives from FineWeb variants and DCLM-Edu, sourced from CommonCrawl. In Stage~5 (cooldown, 13.5T--15T tokens), Apertus incorporates the CommonPile, which includes Project Gutenberg (over 75,000 public domain books), pre-1929 books from HathiTrust/Internet Archive, and Library of Congress digitized collections. We selected proxy member books from pre-1928 public domain titles in Project Gutenberg's catalog, ensuring their presence in CommonPile and therefore in Apertus's training data. Proxy non-member books were selected from titles published after 2024, well beyond Apertus's training cutoff. Unlike for Pythia, we did not use a smaller reference model for Apertus, so Reference scores were omitted.

\subsection{Tier Definitions}
\label{app:tiers}

\textbf{Tier~1 (10 books, 1837--2011):} To Kill a Mockingbird, Jane Eyre, Great Expectations, Moby-Dick, The Da Vinci Code, A Game of Thrones, Fifty Shades of Grey, Fahrenheit 451, Hitchhiker's Guide, Wuthering Heights.

\textbf{Tier~3 (10 books, 2024--2025):} The Fury, Intermezzo, Wind and Truth, The Women, Funny Story, All the Colors of the Dark, Witchcraft for Wayward Girls, Creation Lake, The Familiar, The God of the Woods.

\subsection{Books3 Membership Verification}
\label{app:books3}

Of 22 target books: \textbf{15 IN Books3} (A~Tale Dark and Grimm, Ararat, Dead Ringers, Devil Said Bang, Kill the Dead, The Silent Patient, Sandman Slim, Side Jobs, Snowblind, Still Missing, The Birthday Ball, The Everything Box, The Pandora Room, The Perdition Score, The Wrong Dead Guy). \textbf{6 NOT in Books3} (Project Hail Mary, The Kaiju Preservation Society, The Guest List, The Other Half of My Heart, The Wonder of Charlie Anne, The Only Good Indians). \textbf{1 borderline}: Mexican Gothic.


\section{Supplementary Results}
\label{sec:appendix}

\begin{table}[H]
\centering
\footnotesize
\begin{tabular}{lr}
\toprule
Method & AUROC \\
\midrule
Reference   & 80.1 \\
Min-K\%     & 76.5 \\
Perplexity  & 76.0 \\
Min-K\%++   & 68.5 \\
ReCaLL      & 65.3 \\
ConReCall   & 74.5 \\
Zlib        & 51.2 \\
ETP-MIA     & \textbf{84.5} \\
\bottomrule
\end{tabular}
\caption{AUROC scores for detecting the members’ books on the validation set.}
\label{tab:baseline_auroc}
\end{table}

\subsection{TokMI Evaluation}
\label{app:tokmi_eval}

\begin{table}[H]
\centering
\footnotesize
\begin{tabular}{llrr}
\toprule
Selector & Agg. & w/o TokMI & w/ TokMI \\
\midrule
CMI  & STACK & 0.9302 & 0.9343 \\
CMI  & MLP   & 0.9299 & 0.9355 \\
None & MLP   & 0.9289 & 0.9346 \\
\bottomrule
\end{tabular}
\caption{TokMI pipeline improvement (WikiMIA / Pythia-6.9B, $k=30$).}
\label{tab:tokmi}
\end{table}

\begin{table}[H]
\centering
\footnotesize
\begin{tabular}{clr}
\toprule
Rank & Feature & AUROC \\
\midrule
1 & ConReCall\_1.0  & 0.767 \\
2 & ReCaLL          & 0.703 \\
3 & TokMI & 0.606 \\
4 & Min-K\%++\_90    & 0.593 \\
5 & Reference      & 0.577 \\
\bottomrule
\end{tabular}
\caption{Individual signal ranking by family (WikiMIA / Pythia-6.9B).}
\label{tab:tokmi_individual}
\end{table}

\subsection{Aggregator Results}
\label{app:aggregator}

\begin{table}[H]
\centering
\footnotesize
\begin{tabular}{llrrr}
\toprule
{Aggregator} & {Type} & {Mean} & {Std} & {\% $>$ 0.9} \\
\midrule
EXT\_STACK & New & 0.893 & 0.019 & 25.0\% \\
RF         & New & 0.890 & 0.017 & 30.6\% \\
XGB        & New & 0.888 & 0.019 & 22.2\% \\
STACK      & Orig & 0.852 & 0.052 & 22.2\% \\
MLP        & Orig & 0.852 & 0.052 & 22.2\% \\
LR         & Orig & 0.832 & 0.052 & 11.1\% \\
MKMMD      & Orig & 0.820 & 0.045 & 0.0\% \\
\bottomrule
\end{tabular}
\caption{Aggregator ranking (296 runs per aggregator).}
\label{tab:newagg_ranking}
\end{table}

\begin{table}[H]
\centering
\footnotesize
\begin{tabular}{lrrrrrr}
\toprule
{Sel.} & {ES} & {RF} & {XGB} & {ST} & {MLP} & {LR} \\
\midrule
CMI  & .894 & .891 & .888 & .857 & .857 & .833 \\
None & .891 & .891 & .888 & .851 & .850 & .832 \\
mRMR & .892 & .891 & .888 & .853 & .853 & .832 \\
KNN & .888 & .888 & .887 & .847 & .848 & .831 \\
\bottomrule
\end{tabular}
\caption{Mean AUROC by aggregator and selector. ES = EXT\_STACK, ST = STACK.}
\label{tab:newagg_cross}
\end{table}

\subsection{MIMIR 13-gram Evaluation}
\label{app:mimir13gram}

\begin{table}[H]
\centering
\scriptsize
\setlength{\tabcolsep}{3.5pt}
\begin{tabular}{lccccccc}
\toprule
{Method} &
\rotatebox{90}{{arXiv}} &
\rotatebox{90}{{Wikipedia}} &
\rotatebox{90}{{DM Math}} &
\rotatebox{90}{{PubMed}} &
\rotatebox{90}{{GitHub}} &
\rotatebox{90}{{Pile CC}} &
\rotatebox{90}{{HackerNews}} \\
\midrule

\multicolumn{8}{l}{\textit{Pythia-2.8B}} \\
ScaleUp & 50.2 & 50.1 & 50.3 & 50.5 & 50.6 & 50.0 & 50.4 \\
ConReCall & 54.0 & {58.3} & 53.2 & 52.1 & 73.4 & 51.2 & 53.4 \\
Min-K\%++ & 55.6 & 54.5 & {55.5} & 52.6 & 69.4 & 52.0 & 51.5 \\
ReCaLL & 53.9 & 58.1 & 52.7 & 52.3 & 73.3 & 50.7 & 53.4 \\
Reference & 50.8 & 53.2 & 51.8 & 54.1 & 63.8 & 52.8 & 53.1 \\
Perplexity & 50.2 & 54.8 & 51.5 & 53.0 & 71.6 & 51.4 & 51.8 \\
Min-K\% & 53.7 & 55.0 & 53.3 & 53.9 & 71.8 & {54.6} & 52.7 \\
Zlib & 50.6 & 54.9 & 52.0 & 52.8 & 72.7 & 51.3 & 52.7 \\
ETP-MIA & {55.7} & 57.4 & 53.6 & {54.7} & {76.1} & 53.5 & {54.7} \\
\midrule

\multicolumn{8}{l}{\textit{Pythia-6.9B}} \\
ScaleUp & 50.5 & 50.2 & 50.6 & 50.7 & 50.9 & 50.1 & 50.6 \\
ConReCall & 51.1 & 57.1 & 53.1 & 55.6 & 75.0 & 51.6 & 53.8 \\
Min-K\%++ & 54.5 & 55.6 & {54.9} & 51.4 & 71.8 & 51.7 & 52.9 \\
ReCaLL & 50.5 & 56.5 & 51.8 & 51.2 & 74.8 & 51.7 & 53.9 \\
Reference & 52.2 & 53.2 & 51.8 & 53.9 & 63.8 & 52.8 & 53.1 \\
Perplexity & 51.1 & 55.3 & 51.6 & 52.7 & 73.4 & 52.3 & 52.2 \\
Min-K\% & 51.1 & 55.5 & 53.3 & 54.2 & 73.7 & {55.3} & 52.7 \\
Zlib & 50.4 & 55.3 & 52.1 & 52.6 & 74.5 & 52.1 & 53.2 \\
ETP-MIA & {54.8} & {57.6} & 54.7 & {56.0} & {77.3} & 54.0 & {56.3} \\
\midrule

\multicolumn{8}{l}{\textit{Pythia-12B}} \\
ScaleUp & 50.6 & 50.5 & 50.7 & 50.8 & 51.0 & 50.2 & 50.8 \\
ConReCall & 52.1 & 58.9 & 53.8 & 53.3 & 76.0 & 52.1 & 55.2 \\
Min-K\%++ & 52.9 & 58.9 & {55.7} & 54.4 & 72.8 & 54.8 & 52.8 \\
ReCaLL & 52.0 & 59.0 & 52.0 & 52.0 & 75.3 & 50.7 & {55.6} \\
Reference & 53.6 & 54.4 & 51.8 & 53.5 & 63.8 & 53.3 & 54.8 \\
Perplexity & 51.9 & 56.7 & 51.6 & 52.1 & 74.5 & 52.7 & 53.1 \\
Min-K\% & 52.0 & 57.3 & 53.6 & 53.2 & 74.8 & {56.2} & 54.4 \\
Zlib & 51.2 & 56.8 & 52.0 & 52.0 & 75.4 & 52.6 & 54.2 \\
ETP-MIA & {55.9} & {60.8} & 54.0 & {55.5} & {79.7} & 55.4 & 54.3 \\
\midrule

\multicolumn{8}{l}{\textit{Mamba-1.4B}} \\
ScaleUp & 50.4 & 50.1 & 50.5 & 50.3 & 50.7 & 50.0 & 50.4 \\
ConReCall & 51.3 & {54.1} & 52.9 & 51.8 & {72.8} & 54.3 & 53.3 \\
Min-K\%++ & 51.3 & 52.4 & 53.8 & 52.6 & 68.0 & 53.9 & {53.8} \\
ReCaLL & 50.3 & 50.4 & 53.0 & 52.0 & 72.7 & 51.8 & 50.7 \\
Reference & 52.2 & 53.6 & 51.8 & 53.8 & 63.8 & 53.0 & 53.7 \\
Perplexity & 51.0 & 50.3 & 51.6 & 50.3 & 71.5 & 50.2 & 51.3 \\
Min-K\% & 51.0 & 51.3 & 51.6 & 51.7 & 71.9 & 51.3 & 51.3 \\
Zlib & 50.8 & 51.9 & 51.6 & 51.0 & 54.6 & 54.9 & 52.1 \\
ETP-MIA & {55.2} & 53.9 & {54.2} & {55.0} & {72.8} & {56.9} & 52.6 \\
\midrule

\multicolumn{8}{l}{\textit{GPT-NeoX-20B}} \\
ScaleUp & 50.5 & 50.2 & 50.7 & 50.6 & 50.8 & 50.1 & 50.4 \\
ConReCall & 54.3 & 55.8 & 55.4 & 54.0 & 77.5 & 52.3 & 51.0 \\
Min-K\%++ & 60.2 & 69.3 & {55.7} & 59.0 & 76.6 & 55.8 & 56.0 \\
ReCaLL & 54.3 & 55.7 & 55.5 & 54.4 & 77.4 & 52.5 & 51.1 \\
Reference & 53.0 & 54.0 & 53.5 & 53.9 & 64.0 & 53.0 & 53.0 \\
Perplexity & 52.2 & 55.3 & 51.9 & 51.5 & 76.7 & 51.2 & 53.1 \\
Min-K\% & 54.5 & 57.1 & 51.9 & 52.7 & 76.8 & 53.2 & 56.3 \\
Zlib & 50.8 & 51.9 & 51.6 & 51.0 & 54.6 & 54.8 & 52.1 \\
ETP-MIA & {61.9} & {70.2} & 51.3 & {61.2} & {77.8} & {56.4} & {59.3} \\
\bottomrule
\end{tabular}
\caption{MIMIR 13-gram results across domains and models. Reformatted using compact 7-gram table style.}
\label{tab:mimir13gram}
\end{table}

\subsection{MIMIR Low-FPR Performance}
\label{app:mimirtpr}
{\setlength{\intextsep}{5pt}
\begin{table}[H]
\centering\scriptsize\setlength{\tabcolsep}{2.5pt}
\begin{tabular}{llrrrr}
\toprule
 & & \multicolumn{2}{c}{7-gram} & \multicolumn{2}{c}{13-gram} \\
\cmidrule(lr){3-4}\cmidrule(lr){5-6}
Model & Domain & @5\% & @1\% & @5\% & @1\% \\
\midrule
Pythia-2.8B & arXiv & 26.0 & 11.6 & 4.0 & 2.5 \\
 & Wikipedia & 24.2 & 10.7 & 7.7 & 0.5 \\
 & DM Math & 83.8 & 81.9 & 4.0 & 0.8 \\
 & PubMed & 57.9 & 38.6 & 10.2 & 2.0 \\
 & GitHub & 67.8 & 54.6 & 38.1 & 28.9 \\
 & Pile CC & 14.2 & 4.7 & 3.0 & 0.0 \\
 & HackerNews & 13.2 & 0.0 & 4.5 & 2.0 \\
\midrule
Pythia-6.9B & arXiv & 29.8 & 17.8 & 2.0 & 0.0 \\
 & Wikipedia & 24.9 & 13.2 & 10.2 & 2.2 \\
 & DM Math & 88.4 & 88.4 & 4.7 & 1.0 \\
 & PubMed & 55.5 & 42.8 & 6.5 & 2.5 \\
 & GitHub & 65.9 & 54.6 & 43.0 & 31.8 \\
 & Pile CC & 18.9 & 8.0 & 4.5 & 0.0 \\
 & HackerNews & 19.8 & 5.6 & 3.0 & 2.0 \\
\midrule
Pythia-12B & arXiv & 23.6 & 15.4 & 6.5 & 0.0 \\
 & Wikipedia & 26.1 & 16.7 & 11.4 & 2.5 \\
 & DM Math & 88.9 & 88.9 & 2.5 & 1.0 \\
 & PubMed & 52.8 & 44.5 & 9.0 & 3.5 \\
 & GitHub & 69.0 & 65.1 & 46.0 & 35.8 \\
 & Pile CC & 14.2 & 8.2 & 4.5 & 0.2 \\
 & HackerNews & 20.4 & 7.2 & 10.0 & 5.0 \\
\midrule
Mamba-1.4B & arXiv & 38.7 & 31.7 & 10.5 & 3.5 \\
 & Wikipedia & 22.6 & 7.5 & 8.5 & 4.0 \\
 & DM Math & 89.5 & 89.5 & 7.5 & 1.0 \\
 & PubMed & 45.0 & 27.0 & 8.5 & 1.0 \\
 & GitHub & 76.0 & 60.5 & 30.6 & 12.6 \\
 & Pile CC & 16.6 & 6.5 & 6.0 & 2.0 \\
 & HackerNews & 9.0 & 2.0 & 7.5 & 1.0 \\
\midrule
GPT-NeoX-20B & arXiv & 39.2 & 12.1 & 11.1 & 3.0 \\
 & Wikipedia & 35.2 & 11.6 & 21.1 & 13.1 \\
 & DM Math & 90.0 & 90.0 & 8.5 & 1.0 \\
 & PubMed & 48.5 & 18.0 & 10.5 & 4.0 \\
 & GitHub & 80.0 & 67.5 & 45.2 & 20.6 \\
 & Pile CC & 17.6 & 12.1 & 6.5 & 1.0 \\
 & HackerNews & 12.6 & 6.5 & 7.0 & 0.0 \\
\bottomrule
\end{tabular}
\caption{ETP-MIA TPR@5\%FPR and TPR@1\%FPR (\%) on MIMIR, per model and domain, for the 7-gram and 13-gram settings, computed from the per-sample outputs of the runs reported in Tables~\ref{tab:mimir7gram} and~\ref{tab:mimir13gram}. The low-FPR results follow the same ordering as the AUROC results.}
\label{tab:mimirtpr}
\end{table}
}

\subsection{Permutation Feature Importance}
\label{app:importance}

\begin{table}[H]
\centering
\footnotesize
\begin{tabular}{clrr}
\toprule
{Rank} & {Family} & {AUROC Drop} & {Std} \\
\midrule
1 & ConReCall & 0.0662 & 0.014 \\
2 & TokMI     & 0.0353 & 0.008 \\
3 & ReCaLL    & 0.0123 & 0.001 \\
4 & Min-K\%++  & 0.0058 & 0.002 \\
5 & Min-K\% & 0.0058 & 0.003 \\
6 & Reference  & 0.0056 & 0.001 \\
7 & delta\_phi & 0.0014 & 0.002 \\
8 & Zlib      & 0.0001 & 0.000 \\
9 & Perplexity  & $<$0.001 & --- \\
\bottomrule
\end{tabular}
\caption{Feature importance (CMI+STACK, WikiMIA/Pythia-6.9B). Base AUROC = 0.918.}
\label{tab:importance_stack}
\end{table}

\begin{table}[H]
\centering
\footnotesize
\begin{tabular}{clrr}
\toprule
{Rank} & {Family} & {Mean Drop} & {Top-5 \%} \\
\midrule
1 & ConReCall & 0.0074 & 68.8\% \\
2 & Min-K\% & 0.0060 & 75.0\% \\
3 & Min-K\%++  & 0.0054 & 21.9\% \\
4 & delta\_phi & 0.0043 & --- \\
5 & Reference  & 0.0038 & 3.1\% \\
6 & TokMI     & 0.0035 & 6.2\% \\
7 & ReCaLL    & 0.0029 & --- \\
8 & Zlib      & 0.0029 & 25.0\% \\
9 & Perplexity       & 0.0027 & 3.1\% \\
\bottomrule
\end{tabular}
\caption{Cross-dataset importance (CMI+STACK, 14 dataset/model combinations).}
\label{tab:importance_cross}
\end{table}

\subsection{Proxy Size Ablation}
\label{app:proxysize}

\begin{table}[H]
\centering
\footnotesize
\begin{tabular}{lrrr}
\toprule
{Pipeline} & {10\%} & {100\%} & {Retained} \\
\midrule
CMI+STACK & 0.813 & 0.826 & 98.4\% \\
CMI+LR    & 0.804 & 0.813 & 98.9\% \\
CMI+XGB   & 0.806 & 0.839 & 96.1\% \\
CMI+RF    & 0.804 & 0.837 & 96.1\% \\
\bottomrule
\end{tabular}
\caption{AUROC retention at 10\% proxy data.}
\label{tab:proxysize_cross}
\end{table}

\subsection{Real-World Experiment Tables}
\label{app:realworld}

\begin{table}[H]
\centering
\footnotesize
\begin{tabular}{lc}
\toprule
{Metric} & {Value} \\
\midrule
Null mean / SD / range & 0.92 / 0.94 / [0, 4] \\
$p$-value              & 0.003 \\
Pool (non-mem + target) & 40 + 22 = 62 \\
\bottomrule
\end{tabular}
\caption{Permutation test ($n = 1{,}000$).}
\label{tab:permtest}
\end{table}

\begin{table}[H]
\centering
\footnotesize
\begin{tabular}{cr}
\toprule
{Detections} & {Frequency (\%)} \\
\midrule
0 & 39.7 \\
1 & 35.6 \\
2 & 20.5 \\
3 &  3.8 \\
4 &  0.4 \\
\bottomrule
\end{tabular}
\caption{Null distribution breakdown (1,000 permutations).}
\label{tab:permtest_null}
\end{table}

\begin{table}[H]
\centering
\footnotesize
\setlength{\tabcolsep}{5pt}
\begin{tabular}{lccc}
\toprule
{Pipeline} & {Tier 1} & {Tier 2} & {Tier 3} \\
\midrule
CMI+STACK  & 9/10 (90\%) & 4/22 (18\%) & 0/10 (0\%) \\
CMI+MLP    & 9/10 (90\%) & 3/22 (14\%) & 0/10 (0\%) \\
CMI+LR     & 8/10 (80\%) & 2/22 (9\%)  & 0/10 (0\%) \\
None+STACK & 8/10 (80\%) & 7/22 (32\%) & 1/10 (10\%) \\
\bottomrule
\end{tabular}
\caption{Tiered detection rates (Anderson-Darling, Youden).}
\label{tab:tiered_ad}
\end{table}

\begin{table}[H]
\centering
\footnotesize
\begin{tabular}{lrr}
\toprule
{Method} & {Det. / 22} & {Proxy AUROC} \\
\midrule
\multicolumn{3}{l}{\textit{ETP-MIA Aggregated}} \\
\midrule
CMI+STACK  & 4  & 0.984 \\
CMI+MLP    & 3  & 0.982 \\
None+STACK & 7  & 0.976 \\
CMI+LR     & 2  & 0.976 \\
\midrule
\multicolumn{3}{l}{\textit{Individual Signals}} \\
\midrule
ConReCall      & 1  & 0.928 \\
ReCaLL         & 2  & 0.870 \\
TokMI          & 2  & 0.801 \\
Min-K\%++      & 2  & 0.752 \\
delta\_phi     & 2  & 0.682 \\
Min-K\%        & 1  & 0.651 \\
Perplexity     & 1  & 0.640 \\
Zlib           & 13 & 0.655 \\
Reference      & 17 & 0.564 \\
\bottomrule
\end{tabular}
\caption{ETP-MIA vs.\ individual baselines (LLaMA3-70B, 22 targets).}
\label{tab:baselines_agg}
\end{table}

\begin{table}[H]
\centering
\footnotesize
\begin{tabular}{lrr}
\toprule
{Pipeline} & {Detections} & {AUROC} \\
\midrule
CMI+STACK  & 0 & 0.917 \\
CMI+LR     & 1 & 0.872 \\
None+STACK & 3 & 0.887 \\
KNN+STACK & 0 & 0.898 \\
\bottomrule
\end{tabular}
\caption{Apertus-70B control (22 targets). CMI+STACK: 0 detections.}
\label{tab:apertus_agg}
\end{table}

\begin{table}[H]
\centering
\footnotesize
\begin{tabular}{lr}
\toprule
{Book} & {Flagged (\%)} \\
\midrule
Side Jobs           & 52/60 (87\%) \\
A Tale Dark \& Grimm & 50/60 (83\%) \\
The Silent Patient  & 49/60 (82\%) \\
Still Missing       & 42/60 (70\%) \\
\bottomrule
\end{tabular}
\caption{Target book consensus (out of 60 aggregator methods).}
\label{tab:consensus}
\end{table}

\end{document}